\documentclass{article}
\usepackage{iclr2027_conference,times}
\iclrfinalcopy
\usepackage[T1]{fontenc}
\usepackage[utf8]{inputenc}
\usepackage{amsmath,amssymb,booktabs,array,graphicx,xcolor,placeins}
\usepackage{caption}
\usepackage{subcaption}
\definecolor{citecolor}{HTML}{0071BC}
\definecolor{linkcolor}{HTML}{ED1C24}
\usepackage[pagebackref=false,breaklinks=true,colorlinks,citecolor=citecolor,linkcolor=linkcolor,urlcolor=citecolor,bookmarks=false]{hyperref}
\usepackage{url}

\newcommand{\ind}{\mathbf{1}}

\newcommand{\pmv}[2]{\ensuremath{#1\!\pm\!#2}}
\title{When Decodable Grid States Fail to Compose}
\author{Zhiyuan Tao\\
William \& Mary\\
\texttt{ztao01@wm.edu}}
\begin{document}
\maketitle
\lhead{Preprint}

\begin{abstract}
Can a model compute the right intermediate result and still fail to use it? Models often struggle to combine operations they have learned individually. We investigate where these failures arise in Transformers that execute sequences of operations on synthetic grids. On previously unseen pairs of familiar operations, the model's own output head recovers the correct intermediate grid in 98.2\% of trials, yet final accuracy is only 43.5\%. We freeze the model and feed its intermediate prediction back through the original input encoder. This simple intervention raises final accuracy to 81.9\%, close to what the model achieves when given the correct intermediate grid. In separate training experiments, we find that learning to transform continuous hidden states also improves composition without requiring explicit intermediate predictions. Our findings reveal a gap between the information a model can decode from its intermediate states and its ability to use that information in subsequent computation.
\end{abstract}

\section{Introduction}

Consider a model that has learned to rotate a grid clockwise by $90^\circ$ and to shift a grid down one cell. We now ask it to perform both operations in succession, a combination it has never seen during training. The model produces an incorrect grid. Did it make a mistake in the rotation, or did something go wrong when it tried to use the rotated grid?

This distinction is difficult to make from the final output alone. In many neural architectures, successive operations communicate through continuous hidden states \citep{dehghani2019universal,giannou2023looped,hao2025coconut,zhang2025soft}. The result of the rotation may be encoded accurately enough for the model's output head to reconstruct the grid, yet the translation step may still fail to act on it correctly. Understanding such failures requires examining both what information the intermediate state contains and how the next operation uses it.

\begin{figure}[t]
\centering
\includegraphics[width=\linewidth]{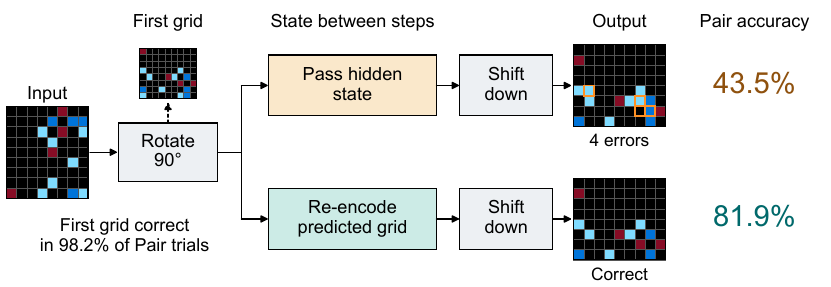}
\caption{\textbf{Re-encoding the first prediction helps the same frozen model complete the task.} On this example (seed 0), the rotation is correct. Passing the hidden state gives four wrong cells (outlined in orange). Re-encoding the grid corrects all four. Percentages cover 204 Pair tasks across five seeds.}
\label{fig:organization}
\end{figure}

We compare three ways of continuing the same computation. We can pass the hidden state directly, decode the model's prediction and feed it back through the input encoder, or supply the correct intermediate grid through that encoder. The weights, instructions, and number of calls remain fixed. On held-out pairs, re-encoding the model's own prediction raises final accuracy from 43.5\% to 81.9\% (Figure~\ref{fig:organization}). Correcting the intermediate prediction as well adds only 1.5 percentage points.

Iterative decoding and neural algorithmic reasoning already use predictions as inputs \citep{ruiz2021iterative,velickovic2022clrs,ibarz2022generalist}. We use this operation as a diagnostic on a model trained to pass hidden states directly. Our synthetic programs make the comparison possible because every operation produces a grid that the model can accept as input. We supply the instructions so that we can study execution separately from inferring a program from demonstrations.

The benefits of changing the intermediate representation extend beyond explicit grid predictions. A model can also improve composition by learning to transform its continuous hidden state between operations. We study how these choices affect generalization to unfamiliar combinations and longer programs, highlighting a distinction between computing an intermediate result and making it usable for the next operation.

\section{Experimental Setup}
\label{sec:setup}
\subsection{Grid Programs and Evaluation Splits}
\label{sec:task-language}

\begin{figure}[!htbp]
  \centering
  \includegraphics[width=\linewidth]{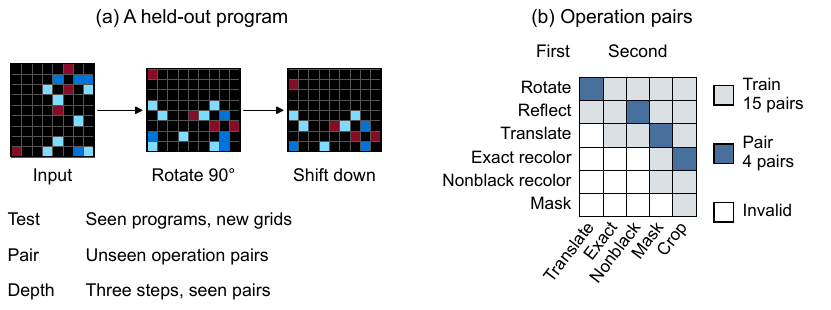}
  \caption{\textbf{A grid program and its evaluation splits.} (a) The reference grids for Figure~\ref{fig:organization} show a clockwise rotation followed by a one-cell shift. (b) Rows give the first operation and columns the second. Exact and Nonblack denote recoloring. Blue cells mark the four pairs withheld from training.}
  \label{fig:task-design}
\end{figure}

\paragraph{Task language.}
We construct a synthetic grid environment inspired by the Abstraction and Reasoning Corpus (ARC) \citep{chollet2019arc} to study how neural networks execute compositions of familiar operations. Each program transforms a two-dimensional grid of colored cells through a sequence of operations drawn from seven families, covering rotation, reflection, translation, two forms of recoloring, masking, and cropping. Figure~\ref{fig:task-design}(a) illustrates a program that rotates a grid clockwise by $90^\circ$ and then shifts it down by one cell.

A specification $c$ determines both the operations and their parameters. Given an input grid $x$, a program $P(c)=(p_1,\ldots,p_K)$ produces a sequence of intermediate grids and a final output $y$,
\begin{equation}
 s_0^*=x,\qquad s_t^*=p_t(s_{t-1}^*),\qquad y=s_K^*.
\label{eq:program}
\end{equation}
Here, $s_t^*$ denotes the ground-truth grid after the first $t$ operations. Each operation maps a grid to another grid, making the task language \emph{closed over grid states}. Consequently, any intermediate result can serve as input to the next operation. We exploit this property in Section~\ref{sec:experiments} to intervene on intermediate representations while keeping the model and instructions fixed.

The main task language imposes a canonical ordering on operation families. This restriction lets us study generalization to unfamiliar combinations within a controlled ordering. Appendix~\ref{app:order} separately examines execution under changes in operation order.

\paragraph{Task construction.}
A task consists of four input--output demonstrations and a query grid generated from the same underlying program. Input grids have between 8 and 14 cells along each dimension. To ensure that the demonstrations identify a unique program within our task language, we retain a task only if exactly one of the 10,920 candidate specifications fits all four demonstrations.

In the main experiments, the executor receives the program specification directly, together with the query grid. This separates errors in program execution from errors in inferring the underlying transformation. We revisit this assumption in Appendix~\ref{app:recognition}, where the program is inferred from demonstrations.

\paragraph{Generalization splits.}
We train on 1,510 tasks comprising 544 single-operation and 966 two-operation tasks. Table~\ref{tab:dataset-splits} summarizes the training and evaluation splits. The \emph{Test} split evaluates familiar programs on independently sampled input grids.

\begin{table}[!htbp]
\caption{\textbf{Training and evaluation splits.} Programs count distinct operation sequences with their parameter values. Multiple tasks can instantiate the same program on different grids.}
\label{tab:dataset-splits}
\centering\small
\begin{tabular}{@{}lrrcl@{}}
\toprule
Split & Tasks & Programs & Steps & Held out from training\\
\midrule
Train & 1,510 & 356 & 1--2 & ---\\
Test & 458 & 356 & 1--2 & Input grids\\
Pair & 204 & 68 & 2 & Operation-family pairs\\
Depth & 180 & 60 & 3 & Three-step programs\\
\bottomrule
\end{tabular}
\end{table}

For \emph{Pair}, we withhold four combinations of operation families from training (Figure~\ref{fig:task-design}(b)). For example, rotation appears as the first operation in training programs and translation appears as the second, but the model never encounters rotation followed by translation. For each held-out pair, both families occur in their respective positions in other training pairs. Every individual operation, including its parameter values, occurs during training. The held-out combinations give rise to 68 distinct two-step programs.

\emph{Depth} introduces a different challenge. Each evaluation program contains three operations, although training programs contain at most two. For a three-step program $(p_1,p_2,p_3)$, all three parameterized pairs $(p_1,p_2)$, $(p_1,p_3)$, and $(p_2,p_3)$ occur in training. The model must therefore compose familiar operations into a longer sequence.

We verify that no evaluation query input or reference intermediate grid in these splits exactly matches a training grid. Appendix~\ref{app:splits} provides the complete split construction and overlap analysis.

\subsection{Execution and State Transfer}
\label{sec:method}
\paragraph{Stepwise execution.}
We study how the representation passed between successive operations affects program execution. Given a program $P(c)=(p_1,\ldots,p_K)$, a Transformer \citep{vaswani2017attention} executes one operation per forward pass, reusing its parameters across all $K$ steps. At step $t$, the instruction token $z_t$ specifies the current operation and its parameters. For example, the program in Figure~\ref{fig:task-design}(a) supplies a rotation instruction on the first call and a translation instruction on the second.

\begin{figure}[!htbp]
\centering
\includegraphics[width=\linewidth]{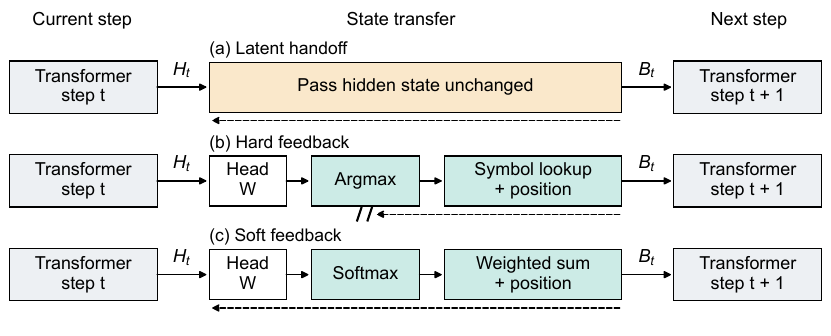}
\caption{\textbf{Three ways to pass a state between operations.} Solid arrows show the forward computation. Dashed arrows indicate whether gradients can pass back through the interface. Argmax blocks this path in (b). Both (b) and (c) reuse the input symbol and position embeddings. Transformer weights are shared across steps within each executor.}
\label{fig:transfer}
\end{figure}

Let $H_t$ denote the hidden representation produced by the current operation and $B_t$ the representation supplied to the next. We express stepwise execution as
\begin{equation}
\begin{aligned}
 B_0 &= \mathcal I(x),\\
 H_t &= T_\theta(B_{t-1},z_t), && 1\leq t\leq K,\\
 B_t &= \mathcal B(H_t), && 1\leq t<K,
\end{aligned}
\label{eq:transfer}
\end{equation}
where $\mathcal I$ is the grid encoder and $\mathcal B$ is the state transfer function. After the final operation, a linear prediction head $W$ produces logits over grid symbols, yielding the final prediction
\begin{equation}
 \widehat y=\mathcal D(W H_K).
\label{eq:final-readout}
\end{equation}
The two stepwise executors share this computational structure and differ in their choice of $\mathcal B$ (Figure~\ref{fig:transfer}). We train them independently under matched conditions. We also consider a whole-task executor that receives the complete program in a single forward pass (Appendix~\ref{app:self-rollout}).

\paragraph{Grid representation.}
We pad input grids to a fixed $S\times S$ canvas, with $S=14$ in the main experiments. Each cell of $q\in\{0,\ldots,10\}^{S\times S}$ contains one of ten colors (0--9) or a padding symbol (10). The encoder adds a learned spatial embedding to a learned symbol embedding,
\begin{equation}
 \mathcal I(q)_{ij}=e_{q_{ij}}+r_{ij},
\label{eq:encode}
\end{equation}
where $e_k,r_{ij}\in\mathbb R^d$. The Transformer maintains a hidden vector of dimension $d$ at each grid position. Given logits $o\in\mathbb R^{11\times S\times S}$, the decoder independently selects the highest-scoring symbol at each position,
\begin{equation}
 \mathcal D(o)_{ij}=\arg\max_{k\in\{0,\ldots,10\}}o_{kij}.
\label{eq:decode}
\end{equation}

\paragraph{Latent handoff and grid-state re-entry.}
The simplest state transfer function is the identity,
\begin{equation}
 \mathcal B_{\rm latent}(H_t)=H_t.
\label{eq:latent}
\end{equation}
Under \emph{latent handoff}, the next operation receives the full continuous hidden representation without additional projection, normalization, or positional encoding. Although execution requires no intermediate predictions, we can inspect the state by applying the model's own output head,
\begin{equation}
 \widehat s_t=\mathcal D(W H_t).
\label{eq:readout}
\end{equation}
This readout leaves the subsequent computation unchanged and lets us measure whether the intermediate grid is decodable.

Under \emph{grid-state re-entry} with hard feedback, we decode the intermediate prediction and pass it through the original grid encoder,
\begin{equation}
 \mathcal B_{\rm hard}(H_t)=\mathcal I\big(\mathcal D(W H_t)\big).
\label{eq:step}
\end{equation}
This operation reduces each hidden vector to a discrete symbol and reconstructs its representation using the same symbol and position embeddings that encode the original input. In Section~\ref{sec:intervention}, we apply this transfer function to a frozen latent executor to measure how the change affects subsequent execution.

\paragraph{Differentiable grid-state re-entry.}
Hard feedback introduces an $\arg\max$ operation that prevents gradients from propagating through intermediate predictions. For end-to-end training, we instead compute the expected symbol embedding under the model's predictive distribution. Let $o_t=W H_t$. At each position $(i,j)$, we define
\begin{equation}
\begin{aligned}
 \pi_{t,kij}&=\operatorname{softmax}(o_{t,\cdot ij})_k,\\
 \mathcal B_{\rm soft}(H_t)_{ij}&=\sum_{k=0}^{10}\pi_{t,kij}e_k+r_{ij}.
\end{aligned}
\label{eq:soft-reentry}
\end{equation}
The resulting representation remains continuous. Its symbol component lies within the convex hull of the learned input embeddings, with spatial information supplied by $r_{ij}$. Appendix~\ref{sec:color} examines the role of this constraint and the effect of sharing the prediction head and embedding parameters across steps.

We train the grid-state executor with \emph{soft feedback} and use the same interface for checkpoint selection and primary evaluation. We also evaluate these checkpoints with hard feedback to measure the effect of discretization. All executors decode their final predictions using $\arg\max$.

\subsection{Training and Evaluation}
\label{sec:training}
\paragraph{Training objective.}
We train all three executors to predict the final output grid. For a program of length $K$, let $o_K$ denote the logits of the final prediction and $\Theta$ the full set of trainable parameters. The training objective is
\begin{equation}
 \mathcal L(\Theta)=\mathbb E_{(x,c,y)\sim\mathcal D_{\rm train}}
 \left[\ell_{\rm grid}(o_K,y)\right],
\label{eq:training-objective}
\end{equation}
where $\ell_{\rm grid}$ is a class-weighted cross-entropy loss over grid cells (Appendix~\ref{app:training}).

Single-operation tasks provide direct supervision for individual transformations. For multi-operation programs, however, the loss depends only on the final prediction. The task generator supplies reference intermediate grids for analysis, but we withhold these targets when training the three main executors. In Section~\ref{sec:readout}, we examine whether the model's output head can nevertheless recover intermediate results during the execution of unfamiliar programs.

\paragraph{Training protocol.}
Each executor uses a four-layer Transformer with a hidden dimension of 512 and approximately 12.9M parameters. We mix single- and two-operation tasks throughout training. Each update draws 64 tasks uniformly with replacement and selects one of the four demonstrations from each task.

We train the two stepwise executors for 15,000 updates using AdamW. For each of five matched random seeds, both models encounter the same examples in the same order and perform one Transformer call per operation. We evaluate validation loss every 250 updates and retain the checkpoint with the lowest loss. The validation tasks use familiar program specifications and are disjoint from Pair and Depth. Appendix~\ref{app:training} provides additional optimization details.

\paragraph{Evaluation.}
We report exact-grid accuracy. A prediction is correct only when every cell matches the target, including the padded region. A single misplaced cell therefore counts as a failure of the entire program.

Unless otherwise stated, we report the mean and sample standard deviation across five random seeds. For paired comparisons, we compute the unrounded accuracy difference within each seed and construct a 95\% confidence interval for the mean difference using Student's $t$ distribution. Evaluation tasks remain fixed across runs, so these intervals quantify variation across training seeds.

\section{Can Models Use What They Decode?}
\label{sec:experiments}
When an executor fails to rotate a grid and then translate it, the final output alone tells us little about where the computation went wrong. The rotation may already be incorrect, or the next operation may struggle to use the representation it receives. To distinguish these possibilities, we first examine what the latent executor has computed after each operation. We then change how it passes that result to the next step while keeping the model weights, instructions, and number of Transformer calls fixed.

\subsection{Reading the Intermediate Grid}
\label{sec:readout}
We begin with the two-step programs in Pair. After the first operation, we apply the executor's own output head to the hidden state $H_1$ and compare the resulting grid with the reference intermediate grid (Equation~\ref{eq:readout}). The second operation still receives the original hidden state, so we can inspect the intermediate prediction without changing the computation.

\begin{figure}[!htbp]
\centering
\includegraphics[width=\linewidth]{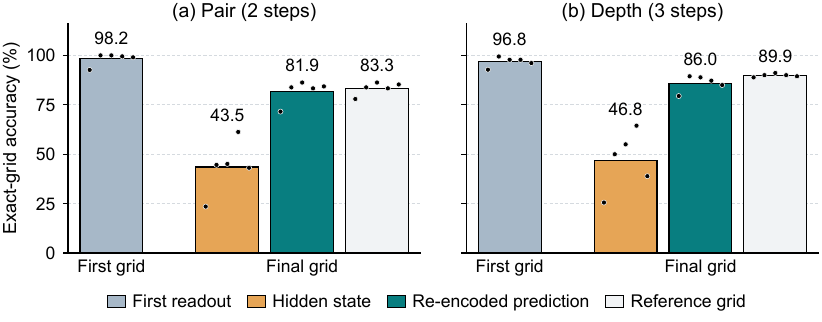}
\caption{\textbf{Reading a correct grid and using it are different tests.} The first bar in each panel shows the frozen latent model's readout after one step. The other bars show final accuracy when each subsequent step receives the hidden state, the re-encoded prediction, or the encoded reference grid. Bars average five seeds (dots). All conditions use the same checkpoint within each seed.}
\label{fig:probe}
\end{figure}

The executor correctly decodes the intermediate grid in 98.2\% of trials, yet produces the correct final grid in only 43.5\% (Figure~\ref{fig:probe}(a)). Even when the intermediate grid is decoded correctly, 55.9\% of executions end in an incorrect final grid. Almost all failures occur after a correct first-step readout (Appendix Table~\ref{tab:pair-contingency}).

An independently trained linear probe recovers the intermediate grid with similar accuracy. On longer programs in Depth, the executor's own readout accuracy also declines with each successive operation (Appendix Tables~\ref{tab:probe-new} and~\ref{tab:native-head}).

These observations establish that the information needed to reconstruct the intermediate grid is usually available in the hidden state. They leave open whether the next operation can use that information. We test this by giving the executor the grid it has just predicted.

\subsection{Re-encoding the Model's Own Predictions}
\label{sec:intervention}
We freeze each latent executor and change only the state passed between successive operations. During ordinary execution, the next operation receives the hidden state $H_t$ directly. In our intervention, we decode $H_t$ into a grid and pass it through the same encoder used for the original input.

We also evaluate the executor with the reference intermediate grid to measure the additional benefit of correcting intermediate errors. We apply each condition at every nonfinal step and evaluate it on the full split. The weights, instructions, and number of Transformer calls remain fixed throughout.

Re-encoding the model's own predictions raises final accuracy from 43.5\% to 81.9\% on Pair and from 46.8\% to 86.0\% on Depth (Figure~\ref{fig:probe}). All five seeds improve on both splits. The mean gains are 38.3 percentage points on Pair (95\% paired CI, 26.3--50.4) and 39.2 points on Depth (24.5--53.9).

Supplying the correct intermediate grids improves accuracy by a further 1.5 percentage points on Pair and 3.9 points on Depth (Appendix Table~\ref{tab:latent-interventions}). Most of the improvement therefore comes from re-encoding predictions the model already makes. The same executor can complete many previously failed programs once its intermediate predictions are presented in the format it receives at the start of execution.

\subsection{When Does Re-encoding Help?}
\label{sec:why}
The effect of re-encoding varies considerably across operation pairs (Table~\ref{tab:frozen-pairs}). When rotation precedes translation or translation precedes masking, the latent executor fails on most inputs. Re-encoding its own predictions brings accuracy above 96\% in both cases, close to the accuracy obtained with reference grids. For reflection followed by nonblack recoloring, the executor already solves nearly all tasks using the original hidden state. Here the second operation depends only on the color at the same position.

\begin{table}[!htbp]
\caption{\textbf{The effect of re-encoding varies across held-out operation pairs.} Exact-grid accuracy (\%) averaged over five frozen latent executors. Hidden denotes direct hidden-state transfer. Re-encoded and Reference use the same input encoder with predicted and ground-truth intermediate grids, respectively. $\Delta$ gives the gain from re-encoding the model's prediction in percentage points, computed before rounding.}
\label{tab:frozen-pairs}
\centering\small\setlength{\tabcolsep}{4pt}
\begin{tabular}{@{}lcrrrr@{}}\toprule
Operation pair & Tasks & Hidden & Re-encoded & $\Delta$ (pp) & Reference\\\midrule
Rotate $\to$ translate & 72 & 41.4 & 97.2 & $\mathbf{+55.8}$ & 99.2\\
Translate $\to$ mask & 48 & 25.0 & 96.2 & $\mathbf{+71.3}$ & 96.7\\
Reflect $\to$ nonblack recolor & 48 & 96.2 & 96.7 & $+0.4$ & 99.6\\
Exact recolor $\to$ crop & 36 & 2.2 & 12.2 & $+10.0$ & 12.2\\
\midrule
All pairs & 204 & 43.5 & 81.9 & $+38.3$ & 83.3\\\bottomrule
\end{tabular}
\end{table}

Cropping after exact recoloring remains difficult even when the executor receives the correct intermediate grid. The executor achieves the same mean accuracy of 12.2\% with its own re-encoded predictions and with reference grids. This single operation pair accounts for 85.4\% of all errors remaining on Pair after re-encoding.

The comparison with reference grids helps distinguish these failures. For translation after rotation, the executor can perform the second operation reliably once it receives the intermediate grid through its input encoder. For cropping after recoloring, substantial errors persist even with the correct input. Appendices~\ref{app:latent-interventions}--\ref{app:neighbour} examine hidden states, attention patterns, and local color information.

\section{Learning to Pass Intermediate States}
\label{sec:boundary}
The frozen executor benefits from grid feedback even though it was trained to pass hidden states directly. We next examine how the choice of interface during training affects generalization. We compare executors trained with grid feedback and with learned transformations of the continuous hidden state, keeping the backbone, training examples, and optimization budget fixed.

\subsection{Training with Grid Feedback}
\label{sec:trained}
We train a stepwise executor with soft grid feedback so that gradients from the final prediction can propagate through intermediate steps (Section~\ref{sec:method}). At inference, we evaluate the same checkpoints with both soft and hard feedback.

\begin{table}[!htbp]
\caption{\textbf{Generalization under different training and inference interfaces.} Exact-grid accuracy (\%) reported as mean $\pm$ sample standard deviation over five matched seeds. Rows 1--2 share latent checkpoints, and rows 3--4 share grid-feedback checkpoints. Hard grid feedback re-encodes the model's discrete intermediate prediction.}
\label{tab:state-interface}
\centering\small
\begin{tabular}{@{}llrr@{}}\toprule
Training interface & Inference interface & Pair & Depth\\\midrule
Latent & Latent & $43.5\pm13.4$ & $46.8\pm15.0$\\
Latent & Hard grid & $81.9\pm5.9$ & $86.0\pm4.1$\\\midrule
Soft grid & Soft grid & $88.2\pm3.6$ & $90.9\pm1.3$\\
Soft grid & Hard grid & $88.1\pm3.4$ & $91.0\pm1.5$\\\midrule
Residual adapter & Residual adapter & $77.3\pm5.5$ & $77.1\pm7.0$\\\bottomrule
\end{tabular}
\end{table}

Training with grid feedback yields 88.2\% accuracy on Pair and 90.9\% on Depth (Table~\ref{tab:state-interface}). Compared with the latent executor under its original inference procedure, the gains are 44.7 percentage points on Pair (95\% paired CI, 26.3--63.1) and 44.1 points on Depth (24.2--64.0). All five seeds improve on both splits. On familiar programs, the difference is considerably smaller at 3.2 points.

Soft feedback can preserve information beyond the predicted color of each cell. To examine whether the executor relies on this information at inference, we replace each predicted distribution with its most likely symbol. Accuracy remains at 88.1\% on Pair and 91.0\% on Depth.

With both models passing discrete grids at inference, the executor trained with grid feedback achieves higher mean accuracy than the frozen latent executor from Section~\ref{sec:intervention}. The latter already reaches 81.9\% on Pair and 86.0\% on Depth, indicating that much of the improvement is available even without training the model to use this interface.

\subsection{Do Intermediate States Need to Be Grids?}
\label{sec:continuous}
Grid feedback transforms the hidden state between operations by mapping it through the space of grid symbols. We ask whether the executor can achieve similar improvements by learning a continuous transformation directly.

We insert a residual multilayer perceptron (MLP) between successive operations. At each cell, the MLP takes the normalized hidden vector and predicts a correction that we add to the original vector. We then normalize the resulting state and add the original position embeddings. The executor is trained using only the final-grid loss, without predicting an intermediate grid (Appendix~\ref{app:latent-adapters}).

The residual adapter raises accuracy from 43.5\% to 77.3\% on Pair and from 46.8\% to 77.1\% on Depth (Table~\ref{tab:state-interface}). On Pair, it recovers approximately three quarters of the accuracy gap between latent handoff and soft grid feedback. Across three matched seeds, normalization and position embeddings alone also improve accuracy, although to a lesser extent (Appendix Table~\ref{tab:boundary-components-full}).

These results show that substantial improvements in composition are possible while keeping intermediate states continuous. Grid feedback achieves the highest mean accuracy on both splits among the interfaces we evaluate. We examine the contributions of color normalization and parameter sharing in Appendices~\ref{sec:color} and~\ref{app:untied}.

\section{Composition and Program Length}
\label{sec:objects}
The latent executor struggles both with unfamiliar pairs of operations and with programs longer than those seen during training. To examine how these difficulties relate, we vary program length in two ways. We first extend the training programs to three operations while preserving the held-out pairs. We then evaluate the original models on programs of up to six operations.

\paragraph{Training on longer programs.}
We add 600 three-step tasks to the training set. None of the new programs appears in Depth or contains a held-out operation pair. Both evaluation sets remain unchanged.

With three-step programs included in training, latent accuracy on Depth rises from 46.8\% to 86.4\%, approaching the 89.6\% achieved with soft grid feedback. The gap between the two interfaces narrows from 44.1 to 3.2 percentage points. On Pair, grid feedback retains a substantial advantage, reaching 82.5\% compared with 54.8\% for latent handoff across five seeds (Appendix Table~\ref{tab:train3}). Training on longer programs largely closes the performance gap at that length, while unfamiliar operation combinations remain difficult.

\begin{figure}[!htbp]
\centering
\includegraphics[width=\linewidth]{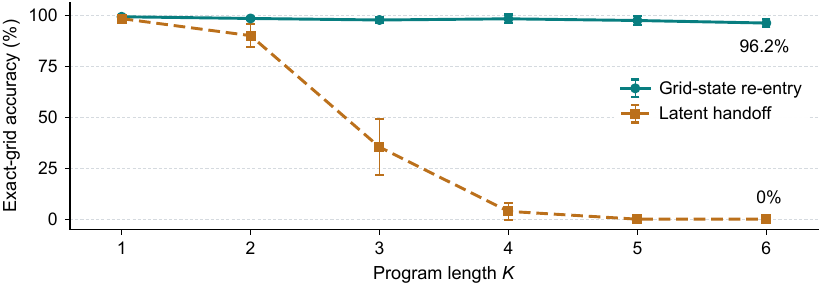}
\caption{\textbf{Grid feedback sustains accuracy as program length increases.} Both executors are trained on programs of at most two operations. Each point reports exact-grid accuracy on 240 input--program pairs drawn from a separate evaluation suite that excludes cropping. Error bars show sample standard deviations across five matched seeds.}
\label{fig:chain-length}
\end{figure}

\paragraph{Executing longer programs.}
We next return to the original models trained on programs of at most two operations. To examine how execution scales when individual operations are reliable, we construct a separate evaluation suite using 33 non-crop operations that each achieve at least 95\% validation accuracy pooled over three whole-task checkpoints. We evaluate 240 input--program pairs at each length from one to six (Figure~\ref{fig:chain-length}). Appendix~\ref{app:chain-scaling} details the sampling procedure.

Accuracy with hard grid feedback remains high as programs grow longer, reaching 97.7\% at three steps and 96.2\% at six. Latent handoff falls to 35.3\% at three steps and fails on every five- and six-step task. Within this set of operations, grid feedback supports execution well beyond the lengths encountered during training.

\section{Related Work}
\paragraph{Compositional generalization.}
A model that learns two functions separately may still fail when asked to apply them in succession. This problem has been studied across language understanding, instruction following, and symbolic reasoning \citep{lake2018scan,keysers2020cfq,kim2020cogs}. Similar failures occur in language models that can answer individual questions but struggle when those questions are combined \citep{press2023compositionality}. A related question is whether models can solve problems longer than those seen in training \citep{anil2022length}. We test new pairings and longer sequences separately.

\citet{csordas2022ctlpp} investigate how models combine known functions. They find that successful composition is associated with compatible representations across functions. We examine cases in which the model's output head can already decode the correct result of the first operation. We test whether changing how the second operation receives this result can restore correct execution.

\paragraph{Learning and using intermediate results.}
Several approaches improve compositional generalization by making intermediate results explicit. \citet{ruiz2021iterative} train Transformers to solve a task in successive steps, feeding each predicted output back as the next input. \citet{ramesh2024compositional} find that generating intermediate outputs improves generalization to unseen compositions of functions. Related approaches represent intermediate computations through textual scratchpads \citep{nye2021scratchpads}, visual scratchpads \citep{hu2024sketchpad}, or intermediate hints in neural algorithmic reasoning \citep{velickovic2022clrs}.

Models can also pass continuous representations between steps. Coconut feeds the model's last hidden state back as the next input embedding \citep{hao2025coconut}. Soft Thinking uses a probability-weighted mixture of token embeddings \citep{zhang2025soft}, much as our soft grid feedback combines symbol embeddings at each cell.

In our main experiment, the model has already been trained to pass hidden states directly between operations. We first examine whether it can recover the correct intermediate grid using its own output head. We then feed that prediction back into the same model without retraining. This allows us to measure how much of the failure can be reversed using information the model has already computed.

\paragraph{Visual reasoning and program execution.}
Benchmarks such as CLEVR and CLOSURE study how models combine operations to reason about visual scenes \citep{johnson2017clevr,bahdanau2019closure}. Neural module networks make the individual operations explicit by assigning them to learned modules that can be assembled into programs \citep{andreas2016nmn,johnson2017iep}.

Our tasks are inspired by the Abstraction and Reasoning Corpus (ARC), where a solver must infer a transformation from demonstrations and apply it to a new grid \citep{chollet2019arc}. A wrong answer in this setting can arise because the solver inferred the wrong transformation or because it failed to execute the correct one. We separate these possibilities by supplying the operation sequence in our main experiments. Appendix~\ref{app:recognition} examines execution when the program must first be inferred from demonstrations.

\section{Discussion and Conclusion}
Our experiments reveal a gap between what a model can decode from an intermediate state and what it can use in subsequent computation. An executor can produce a hidden state from which its own output head recovers a correctly rotated grid, yet fail to translate that grid in the next step. Feeding the predicted grid back through the input encoder often allows the same executor to complete the task without any change to its weights.

This finding has implications for how we interpret intermediate representations. A successful readout establishes that information about an intermediate result is present in the hidden state. Whether the model can use that information depends on the computation that follows. Comparing execution from the original state, the re-encoded prediction, and the reference grid provides a way to investigate this distinction directly.

The improvements we observe also extend to continuous representations. A learned residual adapter recovers much of the performance gap without producing intermediate grids. This suggests that learning how to transform a state between operations can itself improve composition. Grid feedback achieves the highest mean accuracy among the interfaces we study, although the relative contributions of the color constraints, position embeddings, and shared parameters remain open.

\paragraph{Limitations.}
Our experiments use synthetic programs in which each operation produces a complete grid. We supply the operation sequence to study execution independently of program inference. In more general visual reasoning tasks, an intermediate image may omit information needed later, such as an occluded object or a previous decision. Extending the same diagnostic to visual scratchpads \citep{hu2024sketchpad,li2025mvoT} could help determine when an intermediate image is sufficient and when additional memory is needed. Even in our controlled setting, cropping after recoloring remains difficult with a correct intermediate grid.

A model can compute a correct intermediate answer and still fail to use it. Understanding compositional generalization therefore requires examining both what a model computes and how subsequent operations use the result.

\subsection*{Reproducibility statement}
Section~\ref{sec:setup} defines the tasks and models. Appendix~\ref{app:training} gives the training protocol, and Appendix~\ref{app:recognition} describes the cached program predictions. See also the \href{https://github.com/ZhiyuanTao623/grid-state-handoff}{project repository}.

\clearpage
\bibliographystyle{iclr2027_conference}
\bibliography{references}

\begin{thebibliography}{26}
\providecommand{\natexlab}[1]{#1}
\providecommand{\url}[1]{\texttt{#1}}
\expandafter\ifx\csname urlstyle\endcsname\relax
  \providecommand{\doi}[1]{doi: #1}\else
  \providecommand{\doi}{doi: \begingroup \urlstyle{rm}\Url}\fi

\bibitem[Andreas et~al.(2016)Andreas, Rohrbach, Darrell, and
  Klein]{andreas2016nmn}
Jacob Andreas, Marcus Rohrbach, Trevor Darrell, and Dan Klein.
\newblock Neural module networks.
\newblock In \emph{CVPR}, 2016.

\bibitem[Anil et~al.(2022)Anil, Wu, Andreassen, Lewkowycz, Misra, Ramasesh,
  Slone, Gur-Ari, Dyer, and Neyshabur]{anil2022length}
Cem Anil, Yuhuai Wu, Anders Andreassen, Aitor Lewkowycz, Vedant Misra, Vinay
  Ramasesh, Ambrose Slone, Guy Gur-Ari, Ethan Dyer, and Behnam Neyshabur.
\newblock Exploring length generalization in large language models.
\newblock In \emph{NeurIPS}, 2022.

\bibitem[Bahdanau et~al.(2019)Bahdanau, de~Vries, O'Donnell, Murty, Beaudoin,
  Bengio, and Courville]{bahdanau2019closure}
Dzmitry Bahdanau, Harm de~Vries, Timothy~J. O'Donnell, Shikhar Murty, Philippe
  Beaudoin, Yoshua Bengio, and Aaron Courville.
\newblock {CLOSURE}: Assessing systematic generalization of {CLEVR} models.
\newblock \emph{arXiv preprint arXiv:1912.05783}, 2019.

\bibitem[Chollet(2019)]{chollet2019arc}
Fran{\c{c}}ois Chollet.
\newblock On the measure of intelligence.
\newblock \emph{arXiv preprint arXiv:1911.01547}, 2019.

\bibitem[Csord{\'a}s et~al.(2022)Csord{\'a}s, Irie, and
  Schmidhuber]{csordas2022ctlpp}
R{\'o}bert Csord{\'a}s, Kazuki Irie, and J{\"u}rgen Schmidhuber.
\newblock {CTL++}: Evaluating generalization on never-seen compositional
  patterns of known functions, and compatibility of neural representations.
\newblock In \emph{EMNLP}, 2022.

\bibitem[Dehghani et~al.(2019)Dehghani, Gouws, Vinyals, Uszkoreit, and
  Kaiser]{dehghani2019universal}
Mostafa Dehghani, Stephan Gouws, Oriol Vinyals, Jakob Uszkoreit, and {\L}ukasz
  Kaiser.
\newblock Universal transformers.
\newblock In \emph{ICLR}, 2019.

\bibitem[Giannou et~al.(2023)Giannou, Rajput, Sohn, Lee, Lee, and
  Papailiopoulos]{giannou2023looped}
Angeliki Giannou, Shashank Rajput, Jy-Yong Sohn, Kangwook Lee, Jason~D. Lee,
  and Dimitris Papailiopoulos.
\newblock Looped transformers as programmable computers.
\newblock In \emph{ICML}, 2023.

\bibitem[Gretton et~al.(2012)Gretton, Borgwardt, Rasch, Sch{\"o}lkopf, and
  Smola]{gretton2012kernel}
Arthur Gretton, Karsten~M. Borgwardt, Malte~J. Rasch, Bernhard Sch{\"o}lkopf,
  and Alexander Smola.
\newblock A kernel two-sample test.
\newblock \emph{JMLR}, 2012.

\bibitem[Hao et~al.(2025)Hao, Sukhbaatar, Su, Li, Hu, Weston, and
  Tian]{hao2025coconut}
Shibo Hao, Sainbayar Sukhbaatar, DiJia Su, Xian Li, Zhiting Hu, Jason Weston,
  and Yuandong Tian.
\newblock Training large language models to reason in a continuous latent
  space.
\newblock In \emph{COLM}, 2025.

\bibitem[Hu et~al.(2024)Hu, Shi, Fu, Roth, Ostendorf, Zettlemoyer, Smith, and
  Krishna]{hu2024sketchpad}
Yushi Hu, Weijia Shi, Xingyu Fu, Dan Roth, Mari Ostendorf, Luke Zettlemoyer,
  Noah~A Smith, and Ranjay Krishna.
\newblock Visual sketchpad: Sketching as a visual chain of thought for
  multimodal language models.
\newblock In \emph{NeurIPS}, 2024.

\bibitem[Ibarz et~al.(2022)Ibarz, Kurin, Papamakarios, Nikiforou, Bennani,
  Csord{\'a}s, Dudzik, Bo{\v{s}}njak, Vitvitskyi, Rubanova, Deac, Bevilacqua,
  Ganin, Blundell, and Veli{\v{c}}kovi{\'c}]{ibarz2022generalist}
Borja Ibarz, Vitaly Kurin, George Papamakarios, Kyriacos Nikiforou, Mehdi
  Bennani, R{\'o}bert Csord{\'a}s, Andrew~Joseph Dudzik, Matko Bo{\v{s}}njak,
  Alex Vitvitskyi, Yulia Rubanova, Andreea Deac, Beatrice Bevilacqua, Yaroslav
  Ganin, Charles Blundell, and Petar Veli{\v{c}}kovi{\'c}.
\newblock A generalist neural algorithmic learner.
\newblock In \emph{LoG}, 2022.

\bibitem[Johnson et~al.(2017{\natexlab{a}})Johnson, Hariharan, van~der Maaten,
  Fei-Fei, Zitnick, and Girshick]{johnson2017clevr}
Justin Johnson, Bharath Hariharan, Laurens van~der Maaten, Li~Fei-Fei,
  C.~Lawrence Zitnick, and Ross Girshick.
\newblock {CLEVR}: A diagnostic dataset for compositional language and
  elementary visual reasoning.
\newblock In \emph{CVPR}, 2017{\natexlab{a}}.

\bibitem[Johnson et~al.(2017{\natexlab{b}})Johnson, Hariharan, Van Der~Maaten,
  Hoffman, Fei-Fei, Lawrence~Zitnick, and Girshick]{johnson2017iep}
Justin Johnson, Bharath Hariharan, Laurens Van Der~Maaten, Judy Hoffman,
  Li~Fei-Fei, C~Lawrence~Zitnick, and Ross Girshick.
\newblock Inferring and executing programs for visual reasoning.
\newblock In \emph{ICCV}, 2017{\natexlab{b}}.

\bibitem[Keysers et~al.(2020)Keysers, Sch{\"a}rli, Scales, Buisman, Furrer,
  Kashubin, Momchev, Sinopalnikov, Stafiniak, Tihon, Tsarkov, Wang, van Zee,
  and Bousquet]{keysers2020cfq}
Daniel Keysers, Nathanael Sch{\"a}rli, Nathan Scales, Hylke Buisman, Daniel
  Furrer, Sergii Kashubin, Nikola Momchev, Danila Sinopalnikov, Lukasz
  Stafiniak, Tibor Tihon, Dmitry Tsarkov, Xiao Wang, Marc van Zee, and Olivier
  Bousquet.
\newblock Measuring compositional generalization: A comprehensive method on
  realistic data.
\newblock In \emph{ICLR}, 2020.

\bibitem[Kim \& Linzen(2020)Kim and Linzen]{kim2020cogs}
Najoung Kim and Tal Linzen.
\newblock {COGS}: A compositional generalization challenge based on semantic
  interpretation.
\newblock In \emph{EMNLP}, 2020.

\bibitem[Lake \& Baroni(2018)Lake and Baroni]{lake2018scan}
Brenden Lake and Marco Baroni.
\newblock Generalization without systematicity: On the compositional skills of
  sequence-to-sequence recurrent networks.
\newblock In \emph{ICML}, 2018.

\bibitem[Li et~al.(2025)Li, Wu, Zhang, Xia, Mao, Dong, Vuli{\'c}, and
  Wei]{li2025mvoT}
Chengzu Li, Wenshan Wu, Huanyu Zhang, Yan Xia, Shaoguang Mao, Li~Dong, Ivan
  Vuli{\'c}, and Furu Wei.
\newblock Imagine while reasoning in space: Multimodal
  visualization-of-thought.
\newblock In \emph{ICML}, 2025.

\bibitem[Lotfi et~al.(2024)Lotfi, Fini, Bengio, Nabi, and Abbe]{lotfi2025chain}
Aryo Lotfi, Enrico Fini, Samy Bengio, Moin Nabi, and Emmanuel Abbe.
\newblock Chain-of-sketch: Enabling global visual reasoning.
\newblock \emph{arXiv preprint arXiv:2410.08165}, 2024.

\bibitem[Nye et~al.(2021)Nye, Andreassen, Gur-Ari, Michalewski, Austin, Bieber,
  Dohan, Lewkowycz, Bosma, Luan, et~al.]{nye2021scratchpads}
Maxwell Nye, Anders~Johan Andreassen, Guy Gur-Ari, Henryk Michalewski, Jacob
  Austin, David Bieber, David Dohan, Aitor Lewkowycz, Maarten Bosma, David
  Luan, et~al.
\newblock Show your work: Scratchpads for intermediate computation with
  language models.
\newblock \emph{arXiv preprint arXiv:2112.00114}, 2021.

\bibitem[Press et~al.(2023)Press, Zhang, Min, Schmidt, Smith, and
  Lewis]{press2023compositionality}
Ofir Press, Muru Zhang, Sewon Min, Ludwig Schmidt, Noah~A Smith, and Mike
  Lewis.
\newblock Measuring and narrowing the compositionality gap in language models.
\newblock In \emph{Findings of EMNLP}, 2023.

\bibitem[Ramesh et~al.(2024)Ramesh, Lubana, Khona, Dick, and
  Tanaka]{ramesh2024compositional}
Rahul Ramesh, Ekdeep~Singh Lubana, Mikail Khona, Robert~P. Dick, and Hidenori
  Tanaka.
\newblock Compositional capabilities of autoregressive transformers: A study on
  synthetic, interpretable tasks.
\newblock In \emph{ICML}, 2024.

\bibitem[Ruiz et~al.(2021)Ruiz, Ainslie, and
  Onta{\~n}{\'o}n]{ruiz2021iterative}
Luana Ruiz, Joshua Ainslie, and Santiago Onta{\~n}{\'o}n.
\newblock Iterative decoding for compositional generalization in transformers.
\newblock \emph{arXiv preprint arXiv:2110.04169}, 2021.

\bibitem[Shi et~al.(2024)Shi, Hong, Deng, Yin, Zaheer, and
  Sutton]{shi2024exedec}
Kensen Shi, Joey Hong, Yinlin Deng, Pengcheng Yin, Manzil Zaheer, and Charles
  Sutton.
\newblock Exedec: Execution decomposition for compositional generalization in
  neural program synthesis.
\newblock In \emph{ICLR}, 2024.

\bibitem[Vaswani et~al.(2017)Vaswani, Shazeer, Parmar, Uszkoreit, Jones, Gomez,
  Kaiser, and Polosukhin]{vaswani2017attention}
Ashish Vaswani, Noam Shazeer, Niki Parmar, Jakob Uszkoreit, Llion Jones,
  Aidan~N. Gomez, {\L}ukasz Kaiser, and Illia Polosukhin.
\newblock Attention is all you need.
\newblock In \emph{NeurIPS}, 2017.

\bibitem[Veli{\v{c}}kovi{\'c} et~al.(2022)Veli{\v{c}}kovi{\'c}, Badia, Budden,
  Pascanu, Banino, Dashevskiy, Hadsell, and Blundell]{velickovic2022clrs}
Petar Veli{\v{c}}kovi{\'c}, Adri{\`a}~Puigdom{\`e}nech Badia, David Budden,
  Razvan Pascanu, Andrea Banino, Misha Dashevskiy, Raia Hadsell, and Charles
  Blundell.
\newblock The {CLRS} algorithmic reasoning benchmark.
\newblock In \emph{ICML}, 2022.

\bibitem[Zhang et~al.(2025)Zhang, He, Yan, Shen, Zhao, and Wang]{zhang2025soft}
Zhen Zhang, Xuehai He, Weixiang Yan, Ao~Shen, Chenyang Zhao, and Xin~Eric Wang.
\newblock Soft thinking: Unlocking the reasoning potential of {LLM}s in
  continuous concept space.
\newblock In \emph{NeurIPS}, 2025.

\end{thebibliography}
\ifdefined\ICLRseparateAppendix
\else
\clearpage\appendix
\section*{\Large Appendix}
{\hypersetup{linkcolor=black}
\newcommand{\appentry}[2]{\noindent\hspace*{#1}\makebox[2.2em][l]{\ref{#2}}\hyperref[#2]{\nameref*{#2}}\dotfill\pageref{#2}\par}
\appentry{0em}{app:training}
\appentry{1.5em}{app:latent-depth}
\appentry{1.5em}{sec:color}
\appentry{1.5em}{app:dist-match}
\appentry{1.5em}{app:untied}
\appentry{1.5em}{app:latent-adapters}
\appentry{1.5em}{app:train3}
\appentry{1.5em}{app:splits}
\appentry{1.5em}{app:capacity}
\appentry{0em}{app:chain-scaling}
\appentry{0em}{app:diagnostics}
\appentry{1.5em}{app:joint}
\appentry{1.5em}{app:order}
\appentry{0em}{app:recognition}
\appentry{0em}{app:self-rollout}
\appentry{0em}{app:v2-grounded}
\appentry{0em}{app:state}
\appentry{1.5em}{app:commutativity}
\appentry{1.5em}{app:probe-new}
\appentry{1.5em}{app:native-head}
\appentry{1.5em}{app:latent-interventions}
\appentry{1.5em}{app:routing}
\appentry{1.5em}{app:neighbour}
\appentry{0em}{app:adaptations}
}
\medskip
\noindent Throughout the appendix, a \emph{primitive} denotes one parameterized operation, and \emph{second-stage} checkpoints in the grounded-object domain are those trained on composed tasks after the shared primitive initialization.
\bigskip
\setcounter{topnumber}{6}
\setcounter{bottomnumber}{4}
\setcounter{totalnumber}{10}
\renewcommand{\topfraction}{0.92}
\renewcommand{\bottomfraction}{0.80}
\renewcommand{\textfraction}{0.05}
\renewcommand{\floatpagefraction}{0.75}
\setlength{\textfloatsep}{10pt plus 2pt minus 2pt}
\setlength{\floatsep}{8pt plus 2pt minus 2pt}
\setlength{\intextsep}{10pt plus 2pt minus 2pt}
\section{Execution and Supervision Controls}
\label{app:training}
\paragraph{Evidence units.}
We compare five matched seeds for the main experiment and for interventions on the frozen latent models. Whole-task rollout uses three independently trained checkpoints. The object experiments vary second-stage optimization across three runs initialized from one primitive checkpoint. We evaluate this initialization once. All recognition experiments use the same cached descriptions.

\paragraph{Program encoding.}
Operations follow a fixed canonical order. We concatenate one-hot encodings of nine categorical slots into $u(c)\in\mathbb R^{38}$. The specification encoder $E_\phi$ maps $u(c)$ to the 512-dimensional instruction token $z_c$. For step $t$ we retain only the slots of $p_t$ in $c^{(t)}$ and use $z_t=E_\phi(u(c^{(t)}))$.

\paragraph{Training protocol.}
The main interface variants share one training loop.
Each update draws 64 training tasks uniformly with replacement and, for each task, one of its four demonstrations.
One- and two-operation tasks are therefore mixed from the first update, in an expected ratio of 36\% to 64\%, with no curriculum.
For a given seed, the latent-handoff and grid-state executors receive the identical sequence of training examples, since both consume the sampling random stream in the same order.
The loss for the main models is the weighted grid loss of Equation~\ref{eq:gridloss} on the final grid only.
Optimization uses AdamW with learning rate $3\times10^{-4}$, weight decay $0.01$, gradient-norm clipping at $1.0$, batch size $64$ and $15{,}000$ updates.
Every $250$ updates, the final-step loss is evaluated on held-in validation queries under the variant's inference mode, which is soft re-entry for grid-state executors.
The checkpoint with the lowest validation loss is reported.

Training uses 1,510 tasks, including 544 single-operation and 966 two-operation tasks. Final-output targets on the single-operation subset directly teach the primitive-conditioned behavior reused by frozen-checkpoint rollout. The whole-task rollout in Appendix~\ref{app:self-rollout} replaces the full instruction with primitive-specific conditioning and successive predicted grids. The frozen latent intervention in Section~\ref{sec:intervention} preserves the original primitive-specific instructions. On multi-operation tasks, the separately trained grid-state executor learns through the final-grid objective and passes its own predicted states between invocations. Intermediate targets enter the teacher-forced, extra-transition, and supervised-latent controls, but not the primary grid-state executor's multi-operation objective.

Table~\ref{tab:supervision} reports the five-seed grid-state endpoint together with three-seed intermediate-supervision and transition-augmentation controls; the seed count is explicit for every row. All procedures use the supplied task specification. Multi-operation final-target training and teacher-forced intermediate-target training are distinct protocols.

\paragraph{Training loss.}
We use a class-weighted cross-entropy loss to account for the imbalance between foreground colors, background cells, and padding. Given a target grid $y$ and the final prediction logits $o_{ij}\in\mathbb R^{11}$ at each position $(i,j)$, the loss for a single example is
\begin{equation}
 \ell_{\rm grid}(o,y)=
 \frac{\sum_{i,j}\lambda(y_{ij})\,[-\log \operatorname{softmax}(o_{ij})_{y_{ij}}]}
      {\sum_{i,j}\lambda(y_{ij})}.
\label{eq:gridloss}
\end{equation}
We assign weights $\lambda$ of 0.1 to padding, 1 to black background cells, and 2 to nonblack colors. We normalize the loss by the total cell weight within each grid and average over the batch.

\paragraph{Parameter generalization.} The auxiliary parameter split contains 96 single-operation tasks. We report the 48 exact recoloring tasks as Param-Color. The other 48 tasks test four held-out combinations of translation direction and distance, with 12 queries per combination. Each direction and distance occurs individually in training. Across five seeds, both the latent and grid-state models score 0/48 on these translation tasks in every run. These results measure parameter generalization within one operation.
All five primary grid-state seeds solve all 48 Param-Color tasks, giving 48/48 for every seed and 240/240 task--seed trials.

\begin{table}[ht]
\caption{\textbf{Supervision controls.} Mean and sample standard deviation (\%). The seed count is reported per row. The grid-state executor learns from final targets on composed tasks; the teacher-forced variant uses intermediate targets; the transition-augmented whole-task executor adds standalone transition examples.}\label{tab:supervision}
\centering\small\setlength{\tabcolsep}{4pt}
\begin{tabular}{@{}lcrrrr@{}}\toprule
Condition & Seeds & Test & Param-Color & Pair & Depth\\\midrule
Grid-state, final targets (hard) & 5 & $\pmv{94.6}{0.6}$ & $\pmv{100.0}{0.0}$ & $\pmv{88.1}{3.4}$ & $\pmv{91.0}{1.5}$\\
Teacher-forced intermediate targets & 3 & $\pmv{94.2}{0.8}$ & $\pmv{97.2}{2.4}$ & $\pmv{81.9}{2.9}$ & $\pmv{88.1}{2.3}$\\
Whole-task + transition examples & 3 & $\pmv{91.0}{2.8}$ & $\pmv{99.3}{1.2}$ & $\pmv{32.5}{5.6}$ & $\pmv{55.6}{9.1}$\\
\bottomrule
\end{tabular}
\end{table}

Extending whole-task training from 15,000 to 24,600 updates for seed 0 selects the same checkpoint at update 13,500. Test, Param-Color, Pair, and Depth scores remain 93.0, 100.0, 31.4, and 63.3\%, respectively. Table~\ref{tab:supervision} compares this training strategy with additional transition examples and intermediate targets.

\subsection{Latent Handoff}
\label{app:latent-depth}
The latent executor is the matched state-interface control from Table~\ref{tab:state-interface}. It uses the same four-layer, width-512 shared Transformer block as the grid-state executor and applies that block once per supplied primitive. Pixel hidden states pass directly from segment $t$ to segment $t+1$; no intermediate color logits are decoded or re-embedded. Training uses the same 1,510 tasks, exact primitive sequence, 15,000 updates, batch size 64, final-grid loss, and validation-loss checkpoint selection as the grid-state executor. Both contain 12,911,627 parameters and receive no intermediate-grid targets.

\begin{table}[ht]
\caption{\textbf{Latent handoff per seed.} Primitive-aligned latent execution across five seeds, exact-grid accuracy (\%). Hidden pixel states cross primitive boundaries without intermediate decoding.}
\label{tab:latent-segmented-full}
\centering\small\setlength{\tabcolsep}{5pt}
\begin{tabular}{@{}crrrrr@{}}\toprule
Seed & Best update & Test & Param-Color & Pair & Depth\\\midrule
0 & 11,250 & 88.2 & 68.8 & 23.5 & 25.6\\
1 & 15,000 & 93.9 & 100.0 & 44.6 & 50.0\\
2 & 13,000 & 93.0 & 100.0 & 45.1 & 55.0\\
3 & 13,000 & 91.9 & 100.0 & 61.3 & 64.4\\
4 & 9,500 & 90.4 & 75.0 & 43.1 & 38.9\\\midrule
Mean $\pm$ SD & -- & $91.5\pm2.2$ & $88.8\pm15.6$ & $43.5\pm13.4$ & $46.8\pm15.0$\\\bottomrule
\end{tabular}
\end{table}

\subsection{Color Weights and Parameter Sharing}
\label{sec:color}
We vary the interface between successive calls while keeping the backbone, training examples, optimization budget, and checkpoint selection criterion fixed (Figure~\ref{fig:boundary}). Each variant uses three or five seeds. We restrict direct comparisons to matched seeds.

\begin{figure}[htbp]
\centering
\includegraphics[width=\linewidth]{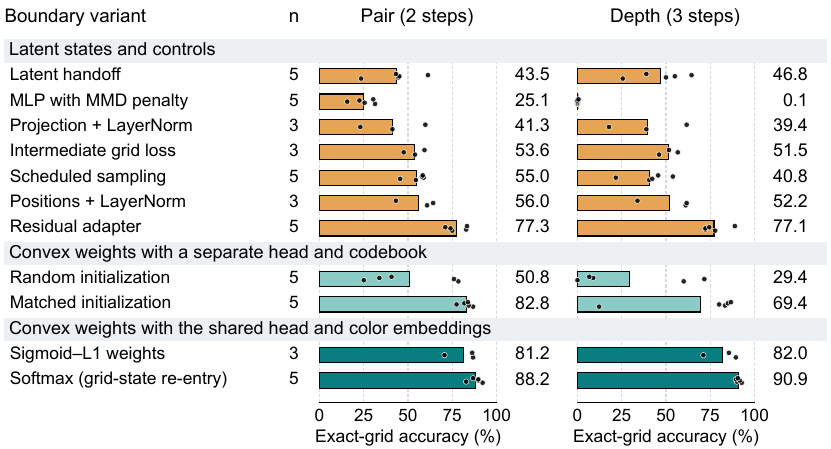}
\caption{\textbf{Sharing the head and color embeddings gives the highest mean accuracy.} Bars and numbers show means, dots show runs, and $n$ counts seeds. The matched untied model starts with copies of both shared modules. Its Depth scores span 12.2--86.7\%, compared with 89.4--92.8\% for shared softmax re-entry (Appendix~\ref{app:untied}).}
\label{fig:boundary}
\end{figure}

The three-seed controls vary the mapping from color scores to embeddings. The five-seed comparison in Appendix~\ref{app:untied} varies whether the intermediate head and embedding table share parameters with the final head and input table.

\begin{table}[ht]
\caption{\textbf{Boundary-component controls.} Exact-grid accuracy (\%). The reset condition preserves hidden states while re-adding spatial positions and applying LayerNorm. Linear re-entry projects to color logits and back through learned color embeddings without softmax or argmax.}
\label{tab:boundary-components-full}
\centering\small\setlength{\tabcolsep}{3.5pt}
\begin{tabular}{@{}lrrrrr@{}}\toprule
Boundary interface & Seed & Best update & Test & Pair & Depth\\\midrule
Positions + LayerNorm & 0 & 10,250 & 93.2 & 60.8 & 61.1\\
 & 1 & 9,000 & 92.4 & 64.2 & 61.7\\
 & 2 & 10,250 & 88.6 & 43.1 & 33.9\\
 & Mean $\pm$ SD & -- & $91.4\pm2.4$ & $56.0\pm11.3$ & $52.2\pm15.9$\\\midrule
Linear logit re-entry & 0 & 2,500 & 76.4 & 12.3 & 0.0\\
 & 1 & 2,250 & 65.1 & 16.2 & 0.0\\
 & 2 & 2,750 & 72.9 & 15.7 & 0.0\\
 & Mean $\pm$ SD & -- & $71.5\pm5.8$ & $14.7\pm2.1$ & $0.0\pm0.0$\\\bottomrule
\end{tabular}
\end{table}

On the three matched seeds in Tables~\ref{tab:boundary-components-full} and~\ref{tab:normalized-reentry}, adding positions and LayerNorm raises Pair accuracy from 37.7\% to 56.0\%. Linear re-entry without normalization reaches 14.7\%. The variants that map color weights to the probability simplex reach 81.2--88.2\%.

\begin{table}[ht]
\caption{\textbf{Normalized color-state re-entry supports composition across parameterizations.} Exact-grid accuracy (\%), mean $\pm$ sample standard deviation over three matched seeds. Linear + LayerNorm controls the scale of an unconstrained logit projection. Sigmoid--L1 and softmax instead map color weights to the probability simplex before re-embedding them with the shared color dictionary. The $T=1$ row reports soft feedback from the first three primary grid-state seeds.}
\label{tab:normalized-reentry}
\centering\small\setlength{\tabcolsep}{4pt}
\begin{tabular}{@{}lcrrrr@{}}\toprule
Boundary state & Seeds & Test & Param-Color & Pair & Depth\\\midrule
Latent handoff & 3 & $91.7\pm3.1$ & $89.6\pm18.0$ & $37.7\pm12.3$ & $43.5\pm15.8$\\
Linear re-entry + LayerNorm & 3 & $90.5\pm4.2$ & $89.6\pm16.3$ & $41.3\pm18.4$ & $39.4\pm21.9$\\
Sigmoid--L1 convex re-entry & 3 & $92.4\pm4.4$ & $98.6\pm1.2$ & $81.2\pm9.2$ & $82.0\pm9.7$\\
Softmax re-entry, $T=2$ & 3 & $94.1\pm1.9$ & $96.5\pm6.0$ & $82.5\pm4.6$ & $86.9\pm3.6$\\
Softmax re-entry, $T=1$ & 3 & $94.9\pm0.3$ & $100.0\pm0.0$ & $88.2\pm4.8$ & $91.5\pm1.4$\\\bottomrule
\end{tabular}
\end{table}

Convex color-state boundaries provide the largest gain in this comparison: sigmoid--L1 and both softmax parameterizations exceed 80\% on Pair and Depth, whereas the scale-normalized linear projection reaches 41.3\%/39.4\%. Across the successful interfaces, each spatial location is represented by normalized convex weights over the input color dictionary and re-entered through the visual input interface.

\begin{table}[ht]
\caption{\textbf{Intermediate supervision recovers part of the Pair gap.} Exact-grid accuracy (\%) per seed for the three seeds shared by latent handoff and the auxiliary-loss control; the auxiliary condition retains latent-to-latent handoff at inference.}
\label{tab:latent-aux}
\centering\small\setlength{\tabcolsep}{4.5pt}
\begin{tabular}{@{}crrrr@{}}\toprule
& \multicolumn{2}{c}{Pair} & \multicolumn{2}{c}{Depth}\\
\cmidrule(lr){2-3}\cmidrule(lr){4-5}
Seed & Latent & + Auxiliary grid loss & Latent & + Auxiliary grid loss\\\midrule
0 & 23.5 & 53.9 & 25.6 & 46.1\\
1 & 44.6 & 47.5 & 50.0 & 56.7\\
2 & 45.1 & 59.3 & 55.0 & 51.7\\\midrule
Mean $\pm$ SD & $37.7\pm12.3$ & $53.6\pm5.9$ & $43.5\pm15.8$ & $51.5\pm5.3$\\\bottomrule
\end{tabular}
\end{table}

\paragraph{Other controls.}
Adding intermediate supervision or occasionally supplying reference grids during training also improves latent handoff on Pair, with smaller gains (Table~\ref{tab:latent-aux} and Appendix~\ref{app:latent-adapters}). Matching the marginal distribution of input embeddings alone performs poorly in our control (Appendix~\ref{app:dist-match}). Deeper one-call models and a recurrent scratchpad also receive different instructions, so those experiments test computation and conditioning jointly (Appendices~\ref{app:capacity} and~\ref{app:adaptations}).

\subsection{Distribution-Matched Latent Control}
\label{app:dist-match}
This control asks whether the composition gain in Figure~\ref{fig:boundary} reduces to resembling the marginal distribution of ordinary visual input, independent of any structural commitment to the color simplex. At each non-final primitive boundary, an otherwise unconstrained two-layer MLP (\texttt{Linear}$\to$\texttt{GELU}$\to$\texttt{Linear}, applied position-wise) replaces the hidden pixel state; nothing in the architecture restricts its output to the color dictionary's span or to a probability simplex. Training adds a multi-scale RBF maximum mean discrepancy (MMD) penalty \citep{gretton2012kernel} between the transformed boundary state and a freshly sampled population of real input-grid embeddings $\mathcal I(x)$, drawn from ordinary task inputs at every update. The reference never contains the current example's true intermediate grid, so the penalty carries only population-level information. The kernel bandwidth (a five-scale multiple of the median heuristic) is recomputed every step from the current batch; boundary and reference vectors are each subsampled to 512 points per update for the kernel evaluation. The boundary MLP adds 525,312 parameters to the 12,911,627-parameter grid-state architecture (+4.1\%).

We select the MMD weight ($\lambda=20$) from a short calibration sweep ($\lambda\in\{5,20,60\}$, reduced step budget) trading off matching strength against task convergence, then train five full seeds at 15,000 updates with the same data, batch size, and validation-loss checkpoint selection as every other boundary control.

\begin{table}[ht]
\caption{\textbf{Marginal distribution matching does not reproduce input-aligned re-entry.} Exact-grid accuracy (\%) and the MMD$^2$ diagnostic, five seeds. ``Observed'' is the MMD$^2$ between the trained boundary state and real input-grid embeddings on held-out two-primitive tasks; ``Floor'' is the same statistic between two disjoint samples of the real embedding population itself. The raw latent-handoff row applies the identical diagnostic to the Table~\ref{tab:latent-segmented-full} checkpoints, with no matching penalty.}
\label{tab:dist-match}
\centering\small\setlength{\tabcolsep}{3.5pt}
\begin{tabular}{@{}crrrcc@{}}\toprule
Seed & Test & Pair & Depth & Observed MMD$^2$ & Floor MMD$^2$\\\midrule
0 & 87.1 & 31.4 & 0.0 & 0.0027 & 0.0010\\
1 & 83.0 & 25.5 & 0.0 & 0.0024 & 0.0007\\
2 & 64.4 & 15.7 & 0.0 & 0.0074 & 0.0008\\
3 & 80.1 & 22.5 & 0.0 & 0.0024 & 0.0011\\
4 & 81.4 & 30.4 & 0.6 & 0.0029 & 0.0008\\\midrule
Mean $\pm$ SD & $79.2\pm8.7$ & $25.1\pm6.4$ & $0.1\pm0.2$ & $0.0036\pm0.0021$ & $0.0009\pm0.0002$\\\midrule
Raw latent handoff (no penalty) & \multicolumn{3}{c}{see Table~\ref{tab:latent-segmented-full}} & $1.44\pm0.20$ & $0.0009\pm0.0002$\\
\bottomrule
\end{tabular}
\end{table}

The penalty reduces observed $\mathrm{MMD}^2$ from $1.44\pm0.20$ to $0.0036\pm0.0021$. The latter value is about four times the estimate for two independent samples of real embeddings. Accuracy remains low on Pair (25.1\%) and Depth (0.1\%).

\subsection{Untied Heads and Codebooks}
\label{app:untied}
We keep the spatial indexing and softmax normalization of grid-state re-entry. At each nonfinal step an independent linear head predicts weights over a separately learned codebook. The 11-entry variant adds 11,275 parameters to the original 12,911,627. The 64-entry variant adds 65,600. Both keep the original training data, backbone, batch size, 15,000 updates, and validation-loss selection rule.

The random variants initialize the boundary head and codebook independently of the output head and input embeddings. The matched variant copies both sets of parameters from the corresponding shared modules. It therefore computes the same function as grid-state re-entry at initialization. The copied parameters subsequently receive their own updates. This control tests the joint effect of sharing the head and the embeddings.

\begin{table}[ht]
\caption{\textbf{Matched initialization improves the untied interface. Sharing both modules gives more consistent Depth results.} Exact-grid accuracy (\%) per seed. The 11-entry variants substitute directly for the primary grid-state interface and use five seeds; the 64-entry variant uses three seeds and tests codebook capacity. The tied row is the primary grid-state endpoint of Table~\ref{tab:state-interface} with soft feedback.}
\label{tab:untied}
\centering\small\setlength{\tabcolsep}{4pt}
\begin{tabular}{@{}lrrrrrr@{}}\toprule
Interface & Seed & Best update & Best val.\ loss & Test & Pair & Depth\\\midrule
Untied, 11 entries & 0 & 13,000 & 0.0283 & 91.9 & 78.4 & 60.0\\
 & 1 & 2,000 & 0.4115 & 52.4 & 25.0 & 0.0\\
 & 2 & 6,250 & 0.0243 & 92.1 & 76.0 & 71.7\\
 & 3 & 3,250 & 0.1863 & 58.5 & 33.8 & 8.9\\
 & 4 & 5,250 & 0.1707 & 64.4 & 40.7 & 6.7\\
 & Mean $\pm$ SD & -- & -- & $71.9\pm18.9$ & $50.8\pm24.8$ & $29.4\pm33.6$\\\midrule
Untied, 64 entries & 0 & 7,000 & 0.0254 & 90.6 & 76.5 & 28.3\\
 & 1 & 4,000 & 0.2574 & 56.8 & 27.9 & 6.1\\
 & 2 & 13,000 & 0.0906 & 87.8 & 64.7 & 50.6\\
 & Mean $\pm$ SD & -- & -- & $78.4\pm18.8$ & $56.4\pm25.3$ & $28.3\pm22.2$\\\midrule
Untied, 11 entries, & 0 & 10,750 & 0.0171 & 91.3 & 86.8 & 12.2\\
\quad matched init. & 1 & 9,500 & 0.0151 & 94.1 & 84.3 & 83.3\\
 & 2 & 11,000 & 0.0208 & 89.7 & 77.5 & 80.0\\
 & 3 & 12,750 & 0.0147 & 90.4 & 81.9 & 85.0\\
 & 4 & 13,250 & 0.0120 & 92.4 & 83.8 & 86.7\\
 & Mean $\pm$ SD & -- & -- & $91.6\pm1.7$ & $82.8\pm3.5$ & $69.4\pm32.1$\\\midrule
Tied (grid-state) & Mean $\pm$ SD & -- & -- & $94.7\pm0.5$ & $88.2\pm3.6$ & $90.9\pm1.3$\\\bottomrule
\end{tabular}
\end{table}

With random initialization, three of five 11-entry runs select an early checkpoint with high validation loss. The other two reach 76.0--78.4\% on Pair. With matched initialization, all five runs reach 77.5--86.8\%. Sharing the head and codebook gives a 5.4-point higher mean on Pair. On Depth, the five shared runs reach 89.4--92.8\%, compared with 12.2--86.7\% for the matched untied runs. Seed 0 accounts for the lowest untied score. The other four reach at least 80.0\%.

\subsection{Adapters and Scheduled Sampling}
\label{app:latent-adapters}
These controls keep latent handoff at inference and give the boundary a learned route back toward an input-like state.
Let $H_t$ be the latent pixel state after step $t$, $R$ the learned spatial position embeddings, $z_{t+1}$ the token of the next primitive, and $\mathrm{LN}_1,\mathrm{LN}_2$ learned LayerNorms.
The \emph{residual adapter} applies, at every non-final boundary,
\begin{equation}
H_t' = \mathrm{LN}_2\bigl(H_t + \mathrm{MLP}(\mathrm{LN}_1(H_t))\bigr) + R,
\label{eq:adapter}
\end{equation}
where the MLP has one hidden layer of width $d$ with GELU activation.
The \emph{conditioned adapter} feeds $[\mathrm{LN}_1(H_t); z_{t+1}]$ to the MLP, giving a projection specific to the next primitive.
Both are trained only with the final-grid loss and add 527,360 and 789,504 parameters (4.1\% and 6.1\%).

\emph{Scheduled sampling} adds no parameters.
During training, each sample's boundary state is replaced by the input encoding $\mathcal I(s^*_t)$ of its reference intermediate grid with probability $\pi_u=\max(0,\,1-u/(0.75\,U))$, where $u$ is the update index and $U=15{,}000$.
Inference and checkpoint selection use pure latent handoff.
Unlike the primary executors, this control receives reference intermediate grids during training.

\begin{table}[ht]
\caption{\textbf{Learned latent interfaces narrow but do not close the gap.} Exact-grid accuracy (\%), mean $\pm$ sample standard deviation. The adapter models pass continuous states at inference. The grid-state comparison uses soft feedback as in Table~\ref{tab:state-interface}.}
\label{tab:latent-adapters}
\centering\small\setlength{\tabcolsep}{4pt}
\begin{tabular}{@{}lccrrr@{}}\toprule
Boundary & Seeds & Added parameters & Test & Pair & Depth\\\midrule
Latent handoff & 5 & -- & $91.5\pm2.2$ & $43.5\pm13.4$ & $46.8\pm15.0$\\
Scheduled sampling toward $\mathcal I(s^*_t)$ & 5 & -- & $93.3\pm1.9$ & $55.0\pm5.5$ & $40.8\pm11.9$\\
Conditioned adapter & 3 & 789,504 & $92.6\pm1.7$ & $65.0\pm3.7$ & $52.0\pm3.6$\\
Residual adapter & 5 & 527,360 & $93.4\pm0.8$ & $77.3\pm5.5$ & $77.1\pm7.0$\\
Grid-state re-entry & 5 & -- & $\mathbf{94.7}\pm0.5$ & $\mathbf{88.2}\pm3.6$ & $\mathbf{90.9}\pm1.3$\\\bottomrule
\end{tabular}
\end{table}

The residual adapter recovers about three quarters of the Pair gap. Per seed, it reaches 75.0, 82.8, 74.0, 71.1 and 83.3\% on Pair and 77.8, 72.2, 72.2, 74.4 and 88.9\% on Depth. Grid-state re-entry is at least as high on Pair in every seed, with one tie, and higher on Depth in every seed. On the first three seeds, the residual adapter averages 77.3\% on Pair and 74.1\% on Depth, compared with 65.0\% and 52.0\% for the conditioned adapter. Scheduled sampling improves Pair on average but lowers Depth.

\subsection{Three-Operation Training}
\label{app:train3}
This experiment adds 600 three-operation training tasks to the original 1,510: three tasks for each of 200 programs drawn from the generator's three-operation pool. None of these programs appears in Depth, and none contains a held-out pair, so Pair and Depth evaluate exactly the original tasks. Program length three is now seen in training, while every Depth program remains unseen. Validation tasks and all other settings are unchanged.

\begin{table}[ht]
\caption{\textbf{With three-operation training, the Pair gap persists.} Exact-grid accuracy (\%), mean $\pm$ sample standard deviation. The scratchpad rows retrain the generic scratchpad of Table~\ref{tab:compute-controls} on the same data, so its third step-position embedding is trained.}
\label{tab:train3}
\centering\small\setlength{\tabcolsep}{4pt}
\begin{tabular}{@{}lcrrr@{}}\toprule
Executor, feedback & Seeds & Test & Pair & Depth\\\midrule
Latent handoff & 5 & $94.2\pm1.6$ & $54.8\pm4.8$ & $86.4\pm3.5$\\
Grid-state re-entry, soft & 5 & $93.3\pm4.5$ & $\mathbf{82.5}\pm13.4$ & $\mathbf{89.6}\pm6.2$\\
Grid-state re-entry, hard & 5 & $91.5\pm7.5$ & $81.2\pm16.0$ & $84.6\pm13.9$\\
Generic scratchpad, soft & 3 & $91.8\pm1.5$ & $33.0\pm3.3$ & $70.6\pm3.4$\\
Generic scratchpad, hard & 3 & $55.2\pm32.7$ & $12.1\pm20.5$ & $22.2\pm38.5$\\\bottomrule
\end{tabular}
\end{table}

Latent handoff rises from 46.8\% to 86.4\% on Depth, which now requires no unseen length. On Pair, which still requires an operation to read the output of a predecessor it was never paired with, grid-state re-entry (soft) leads in every seed: 66.2, 89.2, 99.0, 86.3 and 71.6\% against 57.4, 47.5, 52.5, 57.4 and 59.3\%. With hard feedback the per-seed Pair values are 58.8, 90.2, 99.0, 86.3 and 71.6\%, still above latent handoff in every seed. Depth with hard feedback is not higher than latent handoff on average.

Three-operation training widens the spread of grid-state seeds. On one-operation programs from the chain-length evaluation of Appendix~\ref{app:chain-scaling}, with hard feedback, the five grid-state seeds reach 87.5, 97.5, 99.6, 98.3 and 93.3\%, against 99.2--100.0\% for latent handoff. The two seeds with the lowest Pair accuracy are the two with the lowest single-operation accuracy.

For the generic scratchpad, training the third step-position embedding raises Depth with soft feedback from 0.0\% to 70.6\%, consistent with the untrained embedding limiting its original Depth score. Its Pair accuracy remains 33.0\% with soft feedback, far below grid-state re-entry trained on the same data. The training data also change in this experiment, so the Depth increase cannot be attributed to the embedding alone.

\subsection{Splits and Overlap}
\label{app:splits}
The held-out units differ by split. Pair holds out four operation-family pairs that never co-occur in a training task: rotate with translate, reflect with nonblack recolor, translate with mask, and exact recolor with crop. Its 204 tasks instantiate 68 two-operation programs that contain one of these pairs. Depth contains 180 tasks instantiating 60 three-operation programs; every pair inside them occurs in training, and no three-operation program does. Individual operations and their parameter values are shared with training by design. Input grids are sampled independently for every task, with side lengths from 8 to 14, and the four demonstrations of every task identify a unique program.

We audited exact overlap between training and evaluation grids. The training side contains every input, output and reference intermediate grid of the training demonstrations and queries. For each evaluation query, the audit compares its input, its input--output pair and each of its reference intermediate grids against this set.

\begin{table}[ht]
\caption{\textbf{Exact-match overlap between evaluation queries and training grids.} Counts are queries with an identical grid or pair, and intermediate grids found in the training set.}
\label{tab:overlap}
\centering\small\setlength{\tabcolsep}{4pt}
\begin{tabular}{@{}lrrrr@{}}\toprule
Split & Tasks & Identical input & Identical input--output pair & Identical intermediate grid\\\midrule
Validation & 458 & 0 & 0 & 0 / 322\\
Test & 458 & 0 & 0 & 0 / 322\\
Pair & 204 & 0 & 0 & 0 / 204\\
Depth & 180 & 0 & 0 & 0 / 360\\\bottomrule
\end{tabular}
\end{table}

No audited evaluation grid or pair appears in training. The audit covers exact duplicates of these objects; it does not test for every possible structural regularity shared through the generator.

Pair isolates unseen pairings of operations that are each trained in the role they take in the evaluation. For every one of the 204 Pair tasks $A\rightarrow B$, both at the family level and at the level of parameterized primitives, $A$ and $B$ each appear in single-operation training tasks, $A$ appears as the first operation of other two-operation training programs, and $B$ appears as the second operation of other two-operation training programs. The two operations of a held-out pair never appear together in a training program, in either order. At the primitive level, the 68 Pair programs use 34 distinct parameterized primitives; every $A$ and $B$ appears in at least 16 single-operation training tasks, every $A$ is a first operation in at least 6 training tasks, and every $B$ is a second operation in at least 12. Table~\ref{tab:pair-roles} gives the family-level counts.

\begin{table}[ht]
\caption{\textbf{Every held-out pair combines operations trained in their evaluated roles.} Number of training tasks in which the first operation $A$ and the second operation $B$ of each held-out family pair occur in each role. No training program contains both $A$ and $B$. The last column lists the operations that precede $B$ in training programs.}
\label{tab:pair-roles}
\centering\small\setlength{\tabcolsep}{3pt}
\begin{tabular}{@{}lrrrrl@{}}\toprule
Held-out $A\rightarrow B$ & $A$ alone & $B$ alone & $A$ first & $B$ second & Predecessors of $B$\\\midrule
rotate$\rightarrow$translate & 48 & 128 & 171 & 96 & reflect\\
translate$\rightarrow$mask & 128 & 32 & 408 & 138 & both recolors, reflect, rotate\\
reflect$\rightarrow$nonblack recolor & 64 & 64 & 276 & 132 & rotate, translate\\
exact recolor$\rightarrow$crop & 192 & 16 & 72 & 60 & mask, nonblack recolor, reflect,\\
 & & & & & rotate, translate\\\bottomrule
\end{tabular}
\end{table}

\subsection{Capacity and Modularity Controls}
\label{app:capacity}
A three-seed capacity control increases the one-pass whole-task executor from four layers to eight and twelve layers. The eight-layer model (25.5M parameters) reaches $92.5\pm2.0$/$100.0\pm0.0$/$27.8\pm4.9$/$55.7\pm16.9\%$ on Test/Param-Color/Pair/Depth; the twelve-layer model (38.1M parameters, approximately 15.3 GFLOPs) reaches $91.3\pm1.1$/$100.0\pm0.0$/$30.7\pm2.5$/$54.4\pm8.9\%$. In this three-seed matched-compute control, primitive-aligned re-entry reaches 88.2\%/91.5\% on Pair/Depth, with three calls on Depth.

\begin{table}[htbp]
\caption{\textbf{Depth and recurrent execution controls.} Three-seed means and sample standard deviations (\%). At $K=3$, the twelve-layer model and three calls to the grid-state model each cost about 15.3 GFLOPs. The scratchpad's third step embedding is untrained (Appendix~\ref{app:train3}). The last row uses the first three seeds of Table~\ref{tab:state-interface}.}
\label{tab:compute-controls}\label{tab:scratch-new}
\centering\small\setlength{\tabcolsep}{3.5pt}
\begin{tabular}{@{}lccrrr@{}}\toprule
Execution design & Parameters & Calls & Test & Pair & Depth\\\midrule
Whole-task (one-pass), 8 layers & 25.5M & 1 & $92.5\pm2.0$ & $27.8\pm4.9$ & $55.7\pm16.9$\\
Whole-task (one-pass), 12 layers & 38.1M & 1 & $91.3\pm1.1$ & $30.7\pm2.5$ & $54.4\pm8.9$\\
Generic scratchpad, soft feedback & 12.9M & $K$ & $91.7\pm2.0$ & $27.5\pm5.5$ & $0.0\pm0.0$\\
Generic scratchpad, hard feedback & 12.9M & $K$ & $30.5\pm1.5$ & $2.3\pm3.5$ & $0.0\pm0.0$\\
Grid-state re-entry, soft feedback & 12.9M & $K$ & $\mathbf{94.9}\pm0.3$ & $\mathbf{88.2}\pm4.8$ & $\mathbf{91.5}\pm1.4$\\\bottomrule
\end{tabular}
\end{table}

\paragraph{Depth and compute.}
A twelve-layer one-pass model uses about as much compute as three calls of the four-layer grid-state executor, yet reaches 54.4\% on Depth against 91.5\% (Table~\ref{tab:compute-controls}). A recurrent scratchpad that receives the full specification and a step embedding at every call reaches 27.5\% on Pair, and 33.0\% when trained on three-operation programs (Appendix~\ref{app:train3}). These controls also change how the model receives its instructions, so they test computation and conditioning together.

\paragraph{Specialized executors.} The operation-specific control replaces the shared executor with seven complete 12.9M-parameter networks, one for each operation family. At every supplied step, the external loop selects the corresponding family network, provides the current predicted grid and primitive specification, and passes its output to the next selected network using the same feedback rule as grid-state re-entry. The seven networks contain 90.4M parameters in total but divide the available training transitions by family: 232 nonblack-recolor, 804 exact-recolor, 340 reflection, 632 translation, 76 crop, 173 mask, and 219 rotation transitions. With hard feedback, the collection reaches 85.2/69.4/64.1/74.1\% on Test/Param-Color/Pair/Depth across three seeds. The comparison also changes how many training examples each network sees.

\FloatBarrier
\section{Longer Grid Programs}
\label{app:chain-scaling}
We select operations using the original validation split. All 33 non-crop operations supported by training reach at least 95\% pooled exact-grid accuracy across the three frozen whole-task checkpoints. For each length $K=1,\ldots,6$, we sample 240 input--program pairs with distinct inputs (generation seed 20260921). The numbers of distinct parameterized operation sequences are 33, 173, 220, 223, 240, and 240, respectively. These evaluation tasks play no role in selection.

For $K=1$--$4$, we sample programs from this pool that fit the original specification format. These programs have both the original whole-program token and its supplied primitive decomposition. The original language has one slot per operation family and mutually excludes rotation with reflection and exact with nonblack recoloring; consequently, four is the maximum no-crop length expressible by one whole-program token. For $K=5$--$6$, we sample explicit sequences from the same atomic pool, disallow immediate duplicate requests, and retain programs in which every reference transition changes the grid, every intermediate state is nonempty, and the final program is non-identity. These longer rows test the stability of the primitive interface and have no whole-token score.

Figure~\ref{fig:chain-length} shows the matched executors and Figure~\ref{fig:frozen-length} shows the frozen whole-task models. Table~\ref{tab:chain-scaling} gives the frozen-checkpoint values; Table~\ref{tab:matched-chain-scaling} evaluates the five matched latent/grid-state checkpoint pairs on the identical tasks.

\begin{table}[ht]
\caption{\textbf{Frozen whole-task checkpoints across program lengths.} Exact-grid accuracy (\%, mean $\pm$ sample standard deviation across the three checkpoints) on 240 input--program pairs per length. Joint local requires every primitive to be correct on its reference input state. Lengths 1--4 are representable by one whole-program token; lengths 5--6 exceed what the task language can express in a single specification and have no one-call score.}
\label{tab:chain-scaling}
\centering\small\setlength{\tabcolsep}{5pt}
\begin{tabular}{@{}crrr@{}}
\toprule
Length $K$ & Joint local & Whole task, one call & Same weights, grid-state rollout\\
\midrule
1 & $99.9\pm0.2$ & $99.9\pm0.2$ & $99.9\pm0.2$\\
2 & $100.0\pm0.0$ & $88.2\pm1.3$ & $100.0\pm0.0$\\
3 & $99.2\pm0.8$ & $35.8\pm1.8$ & $99.3\pm0.6$\\
4 & $99.2\pm1.1$ & $0.6\pm0.5$ & $99.6\pm0.7$\\
5 & $98.9\pm0.9$ & -- & $98.9\pm0.9$\\
6 & $99.4\pm0.5$ & -- & $99.6\pm0.4$\\
\bottomrule
\end{tabular}
\end{table}

\begin{table}[ht]
\caption{\textbf{Matched executors across program lengths.} Chain-length scaling on the same 240 input--program pairs per length (\%, mean $\pm$ sample standard deviation across five paired seeds). Grid-state checkpoints use hard predicted-grid feedback; latent checkpoints pass hidden pixel states directly between shared-block applications. All checkpoints are selected on the original validation split before this evaluation.}
\label{tab:matched-chain-scaling}
\centering\small\setlength{\tabcolsep}{9pt}
\begin{tabular}{@{}crr@{}}
\toprule
Length $K$ & Grid-state re-entry & Latent handoff\\
\midrule
1 & $99.2\pm0.7$ & $98.3\pm2.0$\\
2 & $98.4\pm0.7$ & $90.0\pm5.6$\\
3 & $97.7\pm1.7$ & $35.3\pm13.8$\\
4 & $98.2\pm2.1$ & $3.8\pm4.3$\\
5 & $97.4\pm2.3$ & $0.0\pm0.0$\\
6 & $96.2\pm2.1$ & $0.0\pm0.0$\\
\bottomrule
\end{tabular}
\end{table}

\section{Composition and Order}
\label{app:diagnostics}
\subsection{Joint Component Evaluation}\label{app:joint}
For a whole-task executor $A$, let $\widehat F_A(q,r)$ be the predicted grid given grid $q$ and instruction $r$. For task $i$, $L_i^A$ checks whether every supplied operation succeeds on its reference input. $W_i^A$ checks whether the same model solves the complete program in one call.
\begin{equation}
 L_i^A=\prod_{t=1}^{K_i}\ind\left[\widehat F_A(s^*_{i,t-1},p_{it})=s^*_{it}\right],\qquad
 W_i^A=\ind\left[\widehat F_A(x_i,c_i)=y_i\right].
\label{eq:local}
\end{equation}
We compute both indicators for each task and seed. The \emph{composition gap} is $\mathbb{E}[L]-\mathbb{E}[W]$ (Table~\ref{tab:gap}). It compares two success rates. The conditional error rates below restrict the denominator to trials with $L=1$.

\begin{figure}[htbp]
\centering
\includegraphics[width=\linewidth]{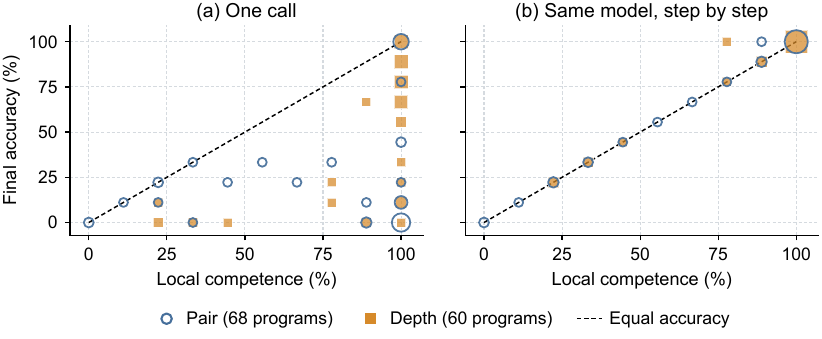}
\caption{\textbf{One call often fails even when every operation succeeds locally.} Each program has three inputs and three frozen checkpoints. Larger symbols represent more programs. (a) Points below the diagonal show a shortfall in one-call accuracy. (b) Only two programs lie above the diagonal during rollout, indicating recovery from earlier errors.}
\label{fig:gap}
\end{figure}

If all operations succeed on their reference inputs, deterministic rollout with the same instructions follows that reference trajectory by induction. The converse need not hold, since a later operation can correct an earlier error. Rollout exceeds local competence for only one of the 68 Pair programs and one of the 60 Depth programs (Figure~\ref{fig:gap}).

\begin{table}[ht]
\caption{\textbf{Component availability and composed accuracy (\%).} Whole-task columns pool three checkpoints; grid-state columns pool all five grid-state checkpoints. ``Last-state oracle'' replaces the input to the final primitive with the reference intermediate grid. ``Two-step familiar'' is the two-operation subset of Test, not the full Test split. The gap is a difference between measured task-level rates.}
\label{tab:gap}
\centering\small
\setlength{\tabcolsep}{5pt}
\begin{tabular}{@{}lrrrrr@{}}
\toprule
Evaluation subset & Local & Whole task & Gap & Grid state & Last-state oracle\\
\midrule
Two-step familiar compositions & 94.5 & 91.5 & 3.0 & 93.5 & 94.9\\
Two-step held-out pairs & 87.4 & 29.2 & 58.2 & 88.1 & 89.2\\
Three-step held-out compositions & 91.7 & 61.3 & 30.4 & 91.0 & 94.0\\
\bottomrule
\end{tabular}
\end{table}

Among trials with all operations correct locally, the one-call model fails on 91.6\% for rotation--translation, 100.0\% for translation--mask, 1.4\% for reflection--nonblack recoloring, and 57.1\% for exact recoloring--cropping (Figure~\ref{fig:families}).

Table~\ref{tab:pair-types} compares the two per-operation models. Their largest gap occurs for translation followed by masking, and the smallest for reflection followed by nonblack recoloring.

\begin{table}[ht]
\caption{\textbf{Accuracy by held-out pair.} Exact-grid accuracy (\%) for the five matched seeds. The grid-state column uses hard feedback. With soft feedback, rotation followed by translation reaches $97.8\pm2.1\%$ and the remaining three rows are unchanged. Counts refer to distinct tasks.}
\label{tab:pair-types}
\centering\small\setlength{\tabcolsep}{6pt}
\begin{tabular}{@{}lcrr@{}}\toprule
Held-out ordered pair & Tasks & Latent handoff & Grid-state re-entry\\\midrule
Exact recolor $\rightarrow$ crop & 36 & $2.2\pm2.3$ & $42.2\pm15.9$\\
Reflect $\rightarrow$ nonblack recolor & 48 & $96.2\pm5.2$ & $97.1\pm3.5$\\
Rotate $\rightarrow$ translate & 72 & $41.4\pm26.5$ & $97.5\pm1.8$\\
Translate $\rightarrow$ mask & 48 & $25.0\pm13.3$ & $99.6\pm0.9$\\\bottomrule
\end{tabular}
\end{table}

\begin{figure}[!htbp]
\centering\includegraphics[width=\linewidth]{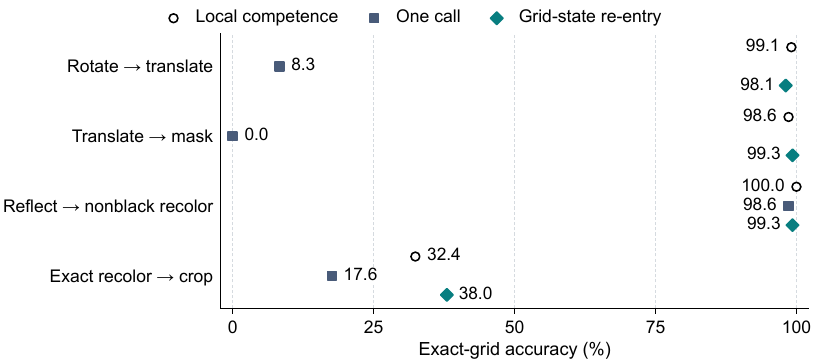}
\caption{\textbf{The gap varies by operation pair.} The whole-task model can execute the components of translation followed by masking on 98.6\% of trials, yet solves none in one call. For recoloring followed by cropping, local competence itself is low. Diamonds show a separately trained grid-state model with hard feedback. Each series pools three seeds.}
\label{fig:families}
\end{figure}
\FloatBarrier

\subsection{Changed-Order Evaluation}\label{app:order}
Counterfactual testing retains each eligible permutation for which the reference program changes the query answer. Changed-order scores use permutations; the same underlying task may contribute more than one permutation. Original-order accuracy uses distinct eligible source tasks (33 Test, 120 Pair, and 90 Depth). Each trained seed is evaluated on the same eligible set.

\begin{table}[ht]
\caption{\textbf{Counterfactual order fidelity of grid-state execution.} Means and sample standard deviations are over five training seeds. Original-order accuracy refers to the eligible intervention subset.}
\label{tab:order}
\centering\small
\setlength{\tabcolsep}{5pt}
\begin{tabular}{@{}lrrrr@{}}
\toprule
Split & Permutations & Original-order accuracy & Old target after change & New target\\
\midrule
Test & 33 & $75.8\pm5.7$ & 0.0 & $82.4\pm5.8$\\
Pair & 120 & $98.3\pm1.3$ & 0.0 & $98.7\pm1.5$\\
Depth & 278 & $88.2\pm3.3$ & 0.0 & $86.8\pm1.2$\\
\bottomrule
\end{tabular}
\end{table}

\section{Recognizing Grid Programs}
\label{app:recognition}
On the 60 sampled Pair tasks, the recognizer identifies every program correctly, yet the whole-task and grid-state executors solve 15 and 53, respectively (seed 0). With a less accurate learned predictor, the stepwise executor solves at most three of 204 Pair tasks across two runs (Appendix~\ref{app:adaptations}). Errors in program inference can overwhelm execution gains.

We retain the full set of cached description requests, including all parsing failures. The model receives four demonstrations as pairs of integer arrays in ARC format and a vocabulary of operations. It has no access to the query output.

\paragraph{Cached program descriptions.}
The recognition sample contains 100 Test, 48 auxiliary parameter, 60 Pair, and 60 Depth tasks. We use the archived description protocol (\texttt{claude-opus-5}, high effort, 32,000 maximum output tokens). We parse each response once and reuse the same specification across executors.
The auxiliary sample contains 26 recoloring and 22 translation tasks. The 246-task analysis retains the recoloring subset (Param-Color) alongside Test, Pair, and Depth. We obtain 232 parseable specifications, including one incorrect specification. The exact counts are 93/100 on Test, 24/26 on Param-Color, 60/60 on Pair, and 54/60 on Depth. We count all 14 parsing failures as execution failures.

With seed 0, the whole-task executor solves 161/246 tasks and the grid-state executor solves 217/246. With soft feedback, the three grid-state runs solve 217, 206, and 219 tasks ($87.0\pm2.8\%$). Their respective counts on Pair are 53, 47, and 52. The recognizer outputs are fixed across runs.

The recognizer correctly specifies 21 of the 22 additional translation tasks. One response is unparseable. The whole-task executor and all three grid-state runs solve none of these tasks. On the complete cache, 252/268 programs are correct. Seed-0 execution scores are 161/268 (60.1\%) and 217/268 (81.0\%), and the three grid-state runs average $79.9\pm2.6\%$.

\FloatBarrier
\section{Frozen Whole-Task Models}\label{app:self-rollout}
Changing the execution schedule of the same whole-task checkpoints raises Pair accuracy from 29.2\% to 87.6\%. This comparison changes both the instructions and the number of calls, so it cannot isolate the effect of re-encoding as in Section~\ref{sec:intervention}.

For each seed, we load one whole-task executor and its specification encoder. With a full instruction token $z_c$, the model predicts the final grid in one call,
\begin{equation}
 \widehat y_A=\mathcal D\big(F_{\theta_A}(\mathcal I(x),z_c)\big),
\label{eq:whole-task}
\end{equation}
where $F_{\theta_A}$ maps the encoded grid and token to logits. In the stepwise condition, we supply one instruction per call and pass the predicted grid through the original encoder. Both conditions use the same weights. We evaluate three independently trained global-grid checkpoints. The object-domain checkpoints share a primitive initialization and vary in second-stage training.

We measure \emph{local competence} by testing each operation on its reference input and requiring every operation to succeed. On Pair, local competence reaches 87.4\%, yet one call with the full specification solves only 29.2\% of tasks. Stepwise execution reaches 87.6\% on Pair and 92.0\% on Depth (Table~\ref{tab:frozen}). On the separate non-crop suite, it reaches 98.9--100\% (Figure~\ref{fig:frozen-length}).

\begin{table}[htbp]
\caption{\textbf{Whole-task models evaluated with frozen weights.} Three checkpoints receive a full program or one operation at a time with hard grid feedback. Local competence uses reference inputs. The last row reports five separately trained grid-state models. All scores are percentages.}
\label{tab:frozen}\label{tab:self-v1}

\centering\small\setlength{\tabcolsep}{3.5pt}
\begin{tabular}{@{}lcrrr@{}}\toprule
Execution & Calls & Test & Pair & Depth\\\midrule
Whole-task executor, one call & 1 & $93.2\pm0.4$ & $29.2\pm2.0$ & $61.3\pm2.2$\\
Whole-task executor, local competence & -- & -- & 87.4 & 91.7\\
Same frozen weights, supplied rollout & $K$ & $\mathbf{95.3}\pm0.3$ & $87.6\pm2.5$ & $\mathbf{92.0}\pm1.2$\\\midrule
Grid-state re-entry, hard feedback & $K$ & $94.6\pm0.6$ & $\mathbf{88.1}\pm3.4$ & $91.0\pm1.5$\\\bottomrule
\end{tabular}
\end{table}

\begin{figure}[!htbp]
\centering
\includegraphics[width=\linewidth]{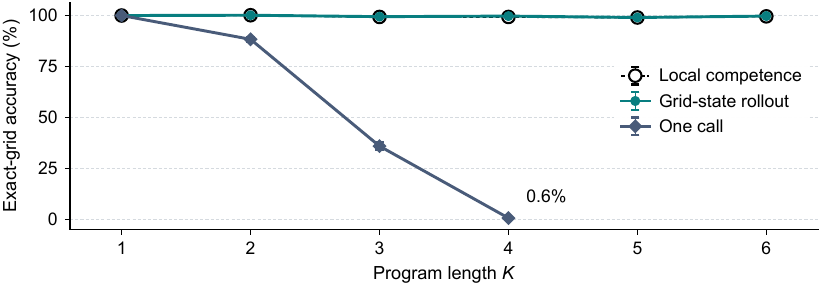}
\caption{\textbf{Frozen whole-task models on the length suite.} One call uses the full program, available only through four steps. Grid-state rollout uses one instruction per call. Open circles show local competence on reference inputs and nearly coincide with rollout. Error bars show sample standard deviations over three checkpoints.}
\label{fig:frozen-length}
\end{figure}

\paragraph{Conditioning sanity check.}
The following control holds the global-grid checkpoint, call count, and hard feedback fixed while changing only the program supplied at each recurrent call.

\begin{table}[ht]
\caption{\textbf{Conditioning sanity check for frozen global-grid checkpoints.} Exact-grid accuracy (\%), mean $\pm$ sample standard deviation over three checkpoints. Every condition uses the identical checkpoint, $K$ calls, and hard discrete feedback; only the program requested at each call changes.}
\label{tab:call-controls}
\centering\small\setlength{\tabcolsep}{6pt}
\begin{tabular}{@{}lrr@{}}\toprule
Program requested at each of $K$ calls & Pair & Depth\\\midrule
Supplied primitive sequence & $\mathbf{87.6}\pm2.5$ & $\mathbf{92.0}\pm1.2$\\
Full program repeated & $3.3\pm1.7$ & $22.6\pm0.8$\\
First primitive repeated & $0.0\pm0.0$ & $0.0\pm0.0$\\
Last primitive repeated & $0.0\pm0.0$ & $0.0\pm0.0$\\
\bottomrule
\end{tabular}
\end{table}

The control verifies that the recurrent evaluation follows the operation supplied at each update. Changed-order results in Table~\ref{tab:self-order} separately test whether the same checkpoint follows a new target when the requested order changes.

\begin{table}[ht]
\caption{\textbf{The same three second-stage whole-task checkpoints improve under grid-state rollout.} Grounded-object exact-grid accuracy (\%), mean $\pm$ sample standard deviation. Each rollout reuses the weights of its one-call counterpart. S--A--T denotes the selector--action--transform holdout, which has two executor calls.}\label{tab:self-v2}
\centering\small\setlength{\tabcolsep}{4pt}
\begin{tabular}{@{}lrrr@{}}\toprule
Split & Tasks & Second-stage model, one call & Same checkpoint, grid-state rollout\\\midrule
Test & 299 & $\pmv{70.2}{1.5}$ & $\pmv{97.9}{0.2}$\\
Cross-step & 210 & $\pmv{18.7}{1.1}$ & $\pmv{98.6}{0.5}$\\
S--A--T (2 calls) & 240 & $\pmv{85.4}{0.7}$ & $\pmv{98.9}{1.2}$\\
\bottomrule
\end{tabular}
\end{table}

Across the global-grid and grounded-object domains, each frozen model achieves higher accuracy with supplied primitive sequences than with a single call. Table~\ref{tab:call-controls} holds the global-grid checkpoint and number of calls fixed while varying the operation requested at each update; the following table applies the same control to the three grounded-object second-stage checkpoints.

\begin{table}[ht]
\caption{\textbf{Conditioning controls in the grounded-object domain.} Three frozen second-stage whole-task checkpoints (\%), mean $\pm$ sample standard deviation. Cross-step and the selector--action--transform (S--A--T) holdout test recombination across supplied primitives.}\label{tab:frozen-controls-v2}
\centering\small\setlength{\tabcolsep}{4pt}
\begin{tabular}{@{}lrrr@{}}\toprule
Conditioning of each second-stage checkpoint & Calls & Cross-step & S--A--T (2 calls)\\\midrule
Full specification, one call & 1 & $\pmv{18.7}{1.1}$ & $\pmv{85.4}{0.7}$\\
Correct primitives & $K$ & $\pmv{98.6}{0.5}$ & $\pmv{98.9}{1.2}$\\
Full specification repeated & $K$ & $\pmv{0.0}{0.0}$ & $\pmv{0.0}{0.0}$\\
First primitive repeated & $K$ & $\pmv{1.4}{0.0}$ & $\pmv{0.0}{0.0}$\\
Last primitive repeated & $K$ & $\pmv{0.0}{0.0}$ & $\pmv{0.0}{0.0}$\\
\bottomrule
\end{tabular}
\end{table}

In the grounded-object domain, full-program repetition reaches 0\% on Cross-step and the S--A--T holdout, compared with 98.6\%/98.9\% with the supplied sequence. Together with the global-grid controls in Table~\ref{tab:call-controls}, these interventions show that each frozen second-stage executor follows the operation assigned to each visual-state update.

\begin{table}[ht]
\caption{\textbf{Changed-order evaluation of frozen checkpoints (\%).} Original-order accuracy uses distinct source tasks; old/new-target scores use changed-answer permutations. Depth has 90 source tasks and 278 permutations, so the denominators differ.}\label{tab:self-order}
\centering\small\setlength{\tabcolsep}{4pt}
\begin{tabular}{@{}lrrrrr@{}}\toprule
Split & Tasks & Permutations & Original order & Old target & New target\\\midrule
Test & 33 & 33 & $\pmv{72.7}{0.0}$ & $\pmv{0.0}{0.0}$ & $\pmv{74.7}{3.5}$\\
Pair & 120 & 120 & $\pmv{99.2}{0.8}$ & $\pmv{0.0}{0.0}$ & $\pmv{99.2}{1.4}$\\
Depth & 90 & 278 & $\pmv{88.5}{2.3}$ & $\pmv{0.0}{0.0}$ & $\pmv{86.2}{1.2}$\\
\bottomrule
\end{tabular}
\end{table}

Changed-order evaluation shows the same transition-level fidelity: when the requested order changes the target, matches to the old target are 0\% across Test, Pair, and Depth, while new-target accuracy is 74.7\%, 99.2\%, and 86.2\%, respectively.

\FloatBarrier
\paragraph{What full-specification recurrence computes.}
Repeating a complete program token does not request additional computation toward the same target: it requests the complete transformation again. We therefore construct the symbolic trajectory $P(x),P^2(x),\ldots,P^K(x)$ and score every frozen-checkpoint recurrent state against its corresponding counterfactual target.

\begin{table}[ht]
\caption{\textbf{Repeated-program diagnosis for frozen whole-task checkpoints} (\%, three seeds). ``Final vs. $P(x)$'' retains the original task target after $K$ full-specification calls; ``Final vs. $P^K(x)$'' uses the symbolic repeated-program target; ``Full trajectory'' requires every recurrent prediction to equal $P^t(x)$. The analysis covers the 179 Depth programs for which all repeated symbolic transitions remain defined.}
\label{tab:repeat-program}
\centering\small\setlength{\tabcolsep}{4pt}
\begin{tabular}{@{}lrrrrr@{}}\toprule
Split & Valid/all & $P^K(x)\ne P(x)$ & Final vs. $P(x)$ & Final vs. $P^K(x)$ & Full trajectory\\\midrule
Test & 458/458 & 286 & $\pmv{36.0}{0.2}$ & $\pmv{92.8}{0.4}$ & $\pmv{92.6}{0.2}$\\
Pair & 204/204 & 168 & $\pmv{3.3}{1.7}$ & $\pmv{32.7}{3.7}$ & $\pmv{26.0}{1.8}$\\
Depth & 179/180 & 128 & $\pmv{22.7}{0.9}$ & $\pmv{58.1}{0.6}$ & $\pmv{54.2}{2.0}$\\
\bottomrule
\end{tabular}
\end{table}
\FloatBarrier

Repeated full-program calls follow the symbolic target $P^K(x)$ on 90.9\% of the 286 changed-target familiar tasks, while matches to the original target fall to 0\%. Among the 168 Pair tasks with changed targets, repeated-target matches reach 35.7\% and original-target matches reach 0\%. Among the 128 Depth tasks for which repetition changes the target, 49.7\% of predictions match the repeated target and 0.3\% match the original target. Table~\ref{tab:repeat-program} includes all 179 valid Depth trajectories. Table~\ref{tab:call-controls} scores the original target on all 180 tasks. Grounded-object analysis likewise uses the tasks for which another complete application preserves the required selection and action preconditions.

Repeating the full instruction can change the requested output, which makes this control sensitive to the semantics of the instruction.
\FloatBarrier

\section{Grounded Object Operations}\label{app:v2-grounded}
The initial eight-layer model, trained on individual operations, solves 97.6\% of the 210 Cross-step tasks when given one instruction at a time. After composition training, the grid-state executor reaches 98.4\% with hard feedback and the one-call executor reaches 18.7\%. High stepwise accuracy thus predates composition training.

We first train a model to select and act on objects, then train it to compose these operations with rotations and reflections. Table~\ref{tab:domain-architecture} compares this domain with the global-grid tasks.

\begin{table}[ht]
\centering\small\setlength{\tabcolsep}{4pt}
\caption{\textbf{Representation and architecture across the two visual domains.} Both domains use the same cell-level visual vocabulary and input-aligned state interface; the grounded-object domain enlarges the canvas and replaces global-operation slots with selector--action slots.}
\label{tab:domain-architecture}
\begin{tabular}{@{}>{\raggedright\arraybackslash}p{0.22\linewidth}>{\raggedright\arraybackslash}p{0.335\linewidth}>{\raggedright\arraybackslash}p{0.335\linewidth}@{}}\toprule
Component & Global-grid domain & Grounded-object domain\\\midrule
Canvas & $14\!\times\!14$ fixed canvas; source grids are $8$--$14$ cells per side & $22\!\times\!22$ fixed canvas; source grids are $14$--$22$ cells per side\\
Visual tokens & One token per canvas cell; 11-entry embedding for colors 0--9 and padding, plus learned row/column position embeddings & Same cell tokenization, color vocabulary, padding symbol, and positional format\\
Specification vector & 9 categorical slots; 38-dimensional slot-wise one-hot vector mapped to one 512-dimensional rule token & 7 categorical slots; 50-dimensional slot-wise one-hot vector mapped to one 512-dimensional rule token\\
Primitive vector & One active global operation family: rotate, reflect, translate, exact recolor, nonblack recolor, mask, or crop & One selector--action step, optionally followed by one rotate/reflect step\\
Executor & Four-layer, width-512 shared Transformer & Eight-layer, width-512 shared Transformer\\
Boundary state & $14\!\times\!14$ grid over the 11 visual classes & $22\!\times\!22$ grid over the same 11 visual classes\\
\bottomrule
\end{tabular}
\end{table}

\paragraph{Primitive acquisition.}
The initial model solves 98.2\% of 3,409 standalone examples across 18 operation categories. Accuracy exceeds 90\% in 17 categories and reaches 89.4\% for moving objects that touch the border.

\paragraph{Composition data and training.}
The composition dataset contains 4,419 training, 300 validation, and 299 Test tasks.
Cross-step holds out bounding-box filling with rotation and object retention with reflection (210 tasks).
The selector--action--transform (S--A--T) split contains 240 held-out combinations with observed constituent pairs.
It uses two executor calls because selector--action forms one learned operation and rotation or reflection forms the second.
The generator filters ambiguous demonstrations and checks evaluation input overlap with training.

Both models start from the same eight-layer primitive checkpoint (width 512, 25.5M parameters). Each update combines 32 composition examples with 32 balanced standalone transitions, weighted equally. We train for 10,000 updates with AdamW, learning rate $10^{-4}$, weight decay 0.01, 1,000 warm-up updates, and gradient clipping at 1. We select checkpoints by validation composition loss every 500 updates. The grid-state model trains with soft feedback and final targets and uses hard feedback at evaluation. Seeds 0--2 vary only the second stage.

Figure~\ref{fig:v2-gap} compares local competence and composed accuracy.

\begin{figure}[t]
\centering\includegraphics[width=\linewidth]{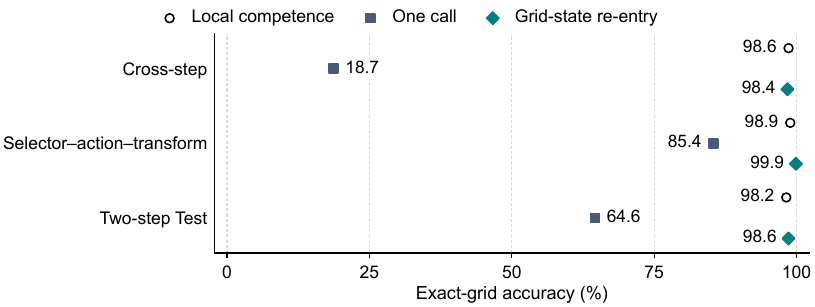}
\caption{\textbf{Object operations followed by grid transformations.} Each row pools three seeds. Open circles show whole-task local competence, squares show one-call accuracy, and diamonds show the separately trained grid-state model with hard feedback. The last row covers two-step Test tasks.}
\label{fig:v2-gap}
\end{figure}

\begin{table}[ht]
\centering\small\setlength{\tabcolsep}{3.5pt}
\caption{\textbf{Grounded operations compose through grid-state re-entry.} Exact accuracy (\%). The first two rows report mean $\pm$ sample standard deviation over three independently optimized second-stage runs initialized from the same primitive checkpoint. ``Shared primitive initialization'' is that single checkpoint before second-stage training and therefore has no seed variation. Cross-step and the selector--action--transform (S--A--T) holdout test composition.}\label{tab:v2-grounded}\label{tab:grounded-main}
\begin{tabular}{@{}lrrr@{}}\toprule
Execution & Test & Cross-step & S--A--T (2 calls)\\
\midrule
Whole task, one call & $\pmv{70.2}{1.5}$ & $\pmv{18.7}{1.1}$ & $\pmv{85.4}{0.7}$\\
Grid-state re-entry, hard & $\pmv{98.1}{0.4}$ & $\pmv{98.4}{0.5}$ & $\pmv{99.9}{0.2}$\\
Shared primitive initialization, rollout & 96.7 & 97.6 & 97.9\\
\bottomrule
\end{tabular}
\end{table}

\begin{table}[ht]
\centering\small\setlength{\tabcolsep}{3.5pt}
\caption{\textbf{Object-domain composition diagnostics,} pooled across three seeds. Gap is computed before rounding; the last-state oracle supplies the reference input to the grid-state executor's final step.}\label{tab:v2-local}
\begin{tabular}{@{}lrrrrrr@{}}\toprule
Subset & Trials & Local & Whole task & Gap & Grid state & Last-state oracle\\
\midrule
Test (two steps) & 738 & 98.2 & 64.6 & 33.6 & 98.6 & 100.0\\
Cross-step & 630 & 98.6 & 18.7 & 79.8 & 98.4 & 100.0\\
S--A--T holdout & 720 & 98.9 & 85.4 & 13.5 & 99.9 & 100.0\\
\bottomrule
\end{tabular}
\end{table}

On Cross-step, the second-stage whole-task executor has 98.6\% joint local competence but 18.7\% one-call accuracy, a 79.8-point composition gap before rounding.
Grid-state re-entry reaches 98.4\%, and rollout from the single shared primitive initialization reaches 97.6\%.
The $70.2\pm1.5\%$ one-call result in Table~\ref{tab:v2-grounded} covers all 299 Test tasks. Table~\ref{tab:v2-local} restricts the comparison to the 246 two-step Test tasks.
After composition training, standalone accuracy remains 98.7--98.9\% for the whole-task model and 98.4--98.9\% for grid-state re-entry. Each category exceeds 90\%.

\section{Commutativity and State Readout}\label{app:state}
\subsection{Matched Reflection--Translation Tasks}\label{app:commutativity}
A separate 3,002-task dataset holds out reflection--translation. Its two core strata balance marginal reflection axes, translation directions, and distances while varying their joint association and whether the operations commute. Each core stratum contains 96 tasks. The additional noncommuting family contains 120 rotation--translation tasks; the commuting families contain 108 geometry--color or masking--recoloring tasks. The matched core strata isolate commutativity, while the broader families test transfer across operation identities. Models are trained separately on this dataset with three seeds; its Test split is distinct from the primary global-grid Test split.

\begin{table}[ht]
\centering\small\setlength{\tabcolsep}{3.5pt}
\caption{\textbf{Commuting and noncommuting pairs.} Exact accuracy (\%) in matched and other-family strata. NC: noncommuting; C: commuting. Execution rows are three-seed mean and standard deviation; joint local competence pools task--seed trials.}\label{tab:state-new}
\begin{tabular}{@{}lrrrr@{}}\toprule
Execution & Core NC & Core C & Family NC & Family C\\
\midrule
Whole task, one call & $\pmv{0.0}{0.0}$ & $\pmv{10.8}{6.8}$ & $\pmv{0.0}{0.0}$ & $\pmv{93.8}{1.4}$\\
Ordered tokens & $\pmv{0.0}{0.0}$ & $\pmv{0.3}{0.6}$ & $\pmv{0.0}{0.0}$ & $\pmv{96.9}{1.4}$\\
Grid-state re-entry, hard & $\pmv{95.1}{2.6}$ & $\pmv{97.6}{1.6}$ & $\pmv{70.6}{22.9}$ & $\pmv{94.8}{1.4}$\\
Joint local competence & 99.3 & 99.7 & 97.8 & 99.1\\
\bottomrule
\end{tabular}
\end{table}

The whole-task model falls below its local competence on both commuting and noncommuting pairs. We count a prediction as correct whenever it matches the target, even if another program produces the same grid. On noncommuting tasks no prediction matches the reversed program's output, so simply reversing the operations cannot account for these errors.

\subsection{Matched Position-Wise Probes}\label{app:probe-new}
We freeze the five latent and five grid-feedback checkpoints in Table~\ref{tab:state-interface} and fit position-wise linear readouts of the first intermediate grid. Each readout uses only the features at the corresponding cell after the first call. Both groups use the same optimizer, budget, and examples. We exclude cases where the first result equals the input or final grid. Training uses 3,064 demonstrations from 766 tasks and validation uses 191 queries. Evaluation retains 297 Test, 204 Pair, and 180 Depth queries.

\begin{table}[ht]
\centering\small\setlength{\tabcolsep}{3.5pt}
\caption{\textbf{The intermediate grid is readable from both matched state families.} Exact-grid accuracy (\%), mean $\pm$ sample standard deviation across five frozen executor seeds. }\label{tab:probe-new}
\begin{tabular}{@{}lrrr@{}}\toprule
Feature source after first primitive & Test & Pair & Depth\\
\midrule
Latent handoff, $H_1$ & $\pmv{97.1}{2.6}$ & $\pmv{97.4}{4.0}$ & $\pmv{95.0}{3.8}$\\
Grid-state executor & $\pmv{98.7}{0.9}$ & $\pmv{98.3}{1.4}$ & $\pmv{97.0}{1.2}$\\
\bottomrule
\end{tabular}
\end{table}

Both models retain a locally decodable grid, yet their end-to-end accuracies differ by roughly 44 points on Pair and Depth. The same pattern appears with their own heads below.

\begin{table}[ht]
\centering\small\setlength{\tabcolsep}{3.5pt}
\caption{\textbf{Scalar readouts from mean-pooled visual tokens} (\%, three seeds). Geometry describes the first transformation; primitive ID is a different classification target.}\label{tab:probe-scalar}
\begin{tabular}{@{}lrrrrr@{}}\toprule
Source / target & Test & Core NC & Core C & Family NC & Family C\\
\midrule
Whole task: geometry & $\pmv{99.8}{0.4}$ & $\pmv{86.5}{14.6}$ & $\pmv{90.6}{6.3}$ & $\pmv{98.9}{1.3}$ & $\pmv{96.9}{2.3}$\\
Whole task: primitive ID & $\pmv{95.5}{0.7}$ & $\pmv{41.7}{34.3}$ & $\pmv{40.3}{23.8}$ & $\pmv{63.9}{10.9}$ & $\pmv{11.7}{12.6}$\\
Ordered: geometry & $\pmv{99.6}{0.2}$ & $\pmv{76.7}{22.6}$ & $\pmv{62.5}{33.1}$ & $\pmv{65.6}{17.8}$ & $\pmv{99.4}{1.1}$\\
Ordered: primitive ID & $\pmv{94.1}{2.0}$ & $\pmv{70.8}{21.3}$ & $\pmv{66.7}{19.0}$ & $\pmv{51.7}{9.3}$ & $\pmv{16.7}{10.0}$\\
Grid-state first call: geometry & $\pmv{100.0}{0.0}$ & $\pmv{100.0}{0.0}$ & $\pmv{100.0}{0.0}$ & $\pmv{100.0}{0.0}$ & $\pmv{100.0}{0.0}$\\
Grid-state first call: primitive ID & $\pmv{99.4}{0.2}$ & $\pmv{100.0}{0.0}$ & $\pmv{99.7}{0.6}$ & $\pmv{98.3}{2.2}$ & $\pmv{99.4}{1.1}$\\
\bottomrule
\end{tabular}
\end{table}

These readouts recover attributes of the first operation even from a model that predicts the answer in one call. They do not reconstruct the intermediate grid.

\subsection{Native Output Heads}
\label{app:native-head}
The position-wise probes above are fitted separately. Here every intermediate state is read with the executor's own output head instead. For grid-state re-entry we report two settings with hard feedback. With \emph{reference input}, each step receives the reference intermediate grid, which isolates whether that step alone is executed correctly. With \emph{free rollout}, each step receives the model's own previous prediction. For latent handoff, the head reads each latent state under free rollout; these readouts are never fed back.

\begin{table}[ht]
\centering\small\setlength{\tabcolsep}{3.5pt}
\caption{\textbf{Intermediate and final grids read by each model's own head.} Exact-grid accuracy (\%) of the intermediate or final grid read with the executor's own head, mean $\pm$ sample standard deviation over the five seeds of Table~\ref{tab:state-interface}.}
\label{tab:native-head}
\begin{tabular}{@{}llrrr@{}}\toprule
Split & Executor, setting & Step 1 & Step 2 & Step 3\\\midrule
Pair & Grid-state, reference input & $98.4\pm1.4$ & $89.2\pm3.2$ & \\
 & Grid-state, free rollout & $98.4\pm1.4$ & $88.1\pm3.4$ & \\
 & Latent handoff, free rollout & $98.2\pm3.2$ & $43.5\pm13.4$ & \\\midrule
Depth & Grid-state, reference input & $97.6\pm0.6$ & $98.9\pm1.1$ & $94.0\pm1.5$\\
 & Grid-state, free rollout & $97.6\pm0.6$ & $96.6\pm1.5$ & $91.0\pm1.5$\\
 & Latent handoff, free rollout & $96.8\pm2.5$ & $78.8\pm14.8$ & $46.8\pm15.0$\\\bottomrule
\end{tabular}
\end{table}

\begin{table}[!htbp]
\caption{\textbf{Joint outcomes of the first readout and final prediction on Pair.} Each of 204 tasks contributes one trial per frozen latent checkpoint across five seeds. The second step receives the original hidden state.}
\label{tab:pair-contingency}
\centering\small
\begin{tabular}{@{}lrrr@{}}\toprule
First readout & Final correct & Final incorrect & Total\\\midrule
Correct & 442 & 560 & 1,002\\
Incorrect & 2 & 16 & 18\\\midrule
Total & 444 & 576 & 1,020\\\bottomrule
\end{tabular}
\end{table}

We pool task--seed trials on Pair and compute the probability of a final error given a correct intermediate readout,
\begin{equation}
 E_{\rm cond}=\Pr\bigl(\widehat y\ne y\mid\widehat s_1=s_1^*\bigr).
 \label{eq:conditional-error}
\end{equation}
For the latent executor, this rate is $560/1{,}002$ (55.9\%) (Table~\ref{tab:pair-contingency}). Among all failed trials, the proportion with a correct first readout is $560/576$ (97.2\%). For the separately trained grid-state model with hard feedback, 1,004 trials have a correct first grid and 894 have both grids correct, giving 110 failures in 1,004 trials (11.0\%). The conditional failure rates use each model's own first-step successes as the denominator. The paired intervals in Section~\ref{sec:experiments} use the five seed-level differences on the full split.

\subsection{Frozen Latent Interventions}
\label{app:latent-interventions}
We freeze five latent executors. For predicted-grid and reference-grid interventions, we replace the state after every nonfinal operation, once on Pair and twice on Depth. We evaluate the mean-shift control on two-operation tasks only. The means used for this shift come from training demonstrations. All reported gains and intervals use unrounded seed-level scores.

\begin{table}[ht]
\centering\small\setlength{\tabcolsep}{3.5pt}
\caption{\textbf{Re-encoding the latent executor's own prediction restores most held-out composition without training.} Exact-grid accuracy (\%), five frozen seeds. Test covers its two-operation tasks.}
\label{tab:latent-interventions}
\begin{tabular}{@{}lrrr@{}}\toprule
State passed to the next operation & Test & Pair & Depth\\\midrule
Latent state, as trained & $89.4\pm3.0$ & $43.5\pm13.4$ & $46.8\pm15.0$\\
Latent state with predecessor mean replaced by successor mean & $87.8\pm4.8$ & $43.8\pm12.4$ & --\\
Input encoding of the model's own decoded grid & $91.1\pm3.9$ & $81.9\pm5.9$ & $86.0\pm4.1$\\
Input encoding of the reference intermediate grid & $93.2\pm1.4$ & $83.3\pm3.2$ & $89.9\pm0.8$\\\bottomrule
\end{tabular}
\end{table}

Re-encoding the model's prediction changes the position signal, the scale of the state, and the information retained after discrete decoding. Supplying the reference grid also removes prediction errors at each boundary. The predicted-grid intervention improves accuracy in all five seeds on both splits. On Pair the gains are 48.0, 39.2, 41.2, 22.1, and 41.2 percentage points. Section~\ref{sec:boundary} compares separately trained interfaces.

At each position we replace the predecessor's mean with the successor's training mean. Intermediate accuracy remains 95.3\% on Pair. Final accuracy is 43.8\%, falling to $34.9\pm10.0\%$ with a different successor's mean. We train a linear classifier on mean-pooled two-step demonstration states to identify the first operation family. On two-step Test demonstrations it reaches 100.0\% on latent states and 47.8\% on reference-grid encodings (majority baseline 42.2\%).

\paragraph{Variation across pairs.}
Latent handoff reaches $41.4\pm26.5\%$ on rotate$\rightarrow$translate (72 tasks) and $25.0\pm13.3\%$ on translate$\rightarrow$mask (48), and re-encoding the model's decoded grid raises these to $97.2\pm5.5\%$ and $96.2\pm7.3\%$. On reflect$\rightarrow$nonblack recolor (48), a cell-wise successor, latent handoff already reaches $96.2\pm5.2\%$. Table~\ref{tab:frozen-pairs} reports the three frozen conditions for each pair. We replayed all 204 Pair queries on each of the five saved checkpoints and verified the totals against the archived split scores for every seed and condition. Exact recolor$\rightarrow$crop (36) stays low under both states ($2.2\%$ and $12.2\%$), compared with 42.2\% for the separately trained grid-state model. Each token's canvas position remains linearly decodable from the latent state with at least 99.1\% accuracy for every predecessor.

\subsection{Attention Routing in Translation}
\label{app:routing}
Translation gives every output cell one known source cell. We record the successor's attention, from every head and layer, while it executes translation after reflect (a pair seen in training, 32 Test tasks) and after rotate (held out, 72 Pair tasks). For each head we compute the mean attention weight placed on the correct source cell, over cells whose source lies inside the grid. The routing head is the one with the highest weight when the input is the re-encoded grid of the held-out pair; it lies in the third or fourth layer in every seed. A layer-by-layer reimplementation of the Transformer reproduces the model's output to within $10^{-3}$.

\begin{table}[ht]
\centering\small\setlength{\tabcolsep}{3.5pt}
\caption{\textbf{The selected head assigns more attention to the source cell on re-encoded grids for both seen and held-out pairs.} Mean attention weight on the correct source cell for the routing head, and final accuracy, five frozen latent-handoff seeds.}
\label{tab:routing}
\begin{tabular}{@{}llrr@{}}\toprule
Input to translate & Pair seen in training & Weight on source (\%) & Final accuracy (\%)\\\midrule
Re-encoded grid, after reflect & yes & $98.9\pm1.4$ & $95.0\pm6.5$\\
Re-encoded grid, after rotate & no & $98.8\pm1.4$ & $97.2\pm5.5$\\
Latent state, after reflect & yes & $34.4\pm26.0$ & $70.6\pm18.3$\\
Latent state, after rotate & no & $38.6\pm34.7$ & $41.4\pm26.5$\\\bottomrule
\end{tabular}
\end{table}

Selecting the best head separately for each latent condition gives $42.1\%$ and $45.5\%$, so no other head routes latent states cleanly. Routing on latent states varies across seeds, from below 7\% in two seeds to 52--66\% in the other three. In the seed with the weakest routing on the seen pair (6\%), that pair still reaches 91\% accuracy, while the held-out pair reaches 38\%. High accuracy on the familiar pair can therefore coexist with low attention to the source in the selected head. Because the head is selected on one of the compared conditions, we use this analysis descriptively.

\subsection{Neighbor Colors}
\label{app:neighbour}
A further probe asks what such a route could exploit. For offsets of one to three cells in the four axis directions, a linear classifier maps the latent state of cell $(i,j)$ to the reference color of cell $(i+\delta_r,j+\delta_c)$, scoring only cells whose neighbor color differs from their own. Probes are fitted on training demonstrations and evaluated on Test queries; results average the twelve offsets.

\begin{table}[ht]
\centering\small\setlength{\tabcolsep}{3.5pt}
\caption{\textbf{Latent tokens partly carry the colors of other cells, in a layout that depends on the predecessor.} Accuracy (\%) of decoding a neighbor's color, five seeds; the majority baseline is $43.7\%$.}
\label{tab:neighbor}
\begin{tabular}{@{}llrr@{}}\toprule
Features & Probe fitted on & After reflect & After rotate\\\midrule
Latent state & all predecessors & $60.3\pm1.9$ & $58.7\pm2.1$\\
Latent state & reflect only & $57.6\pm1.6$ & $47.7\pm3.1$\\
Input encoding of the grid & all predecessors & $48.7\pm0.1$ & $48.5\pm0.1$\\\bottomrule
\end{tabular}
\end{table}

The input encoding contains the current cell's color and position. Latent tokens improve neighbor prediction by about 12 points. A probe trained on reflection loses much of that gain after rotation, whereas training on all predecessors retains it. This suggests that the preceding operation affects how neighboring colors are encoded. The probe cannot establish whether the next operation uses those colors.

\FloatBarrier
\section{Scratchpads and Program Recovery}\label{app:adaptations}
A recurrent-grid control implements a visual scratchpad \citep{lotfi2025chain}. A learned primitive predictor separates program recovery from a frozen backend, following ExeDec's high-level decomposition \citep{shi2024exedec}. Each control isolates one mechanism in the fixed task language.

\paragraph{Generic scratchpad.} Table~\ref{tab:compute-controls} reports both feedback conditions. Each scratchpad call receives the full specification and a learned step embedding. Training on programs of length at most two leaves the third step embedding untrained. Appendix~\ref{app:train3} evaluates the same design with longer training programs.

\paragraph{Learned program recovery.}
A sequential predictor reads the four demonstrations and the current grid, then chooses one of 34 primitives or a stop symbol. A frozen grid-state executor runs each chosen operation with hard feedback for up to three calls. We train the predictor on reference prefixes for 20,000 updates using the 1,510 training tasks and 20,000 additional examples from training specifications. Validation loss on next-operation prediction selects the checkpoint.

On Pair, seeds 0 and 1 recover the exact operation sequence on 0 and 11 of 204 tasks, respectively. The predicted sequences yield 0 and 3 correct final grids. On Depth, neither seed recovers an exact sequence, although seed 1 obtains the correct final grid twice in 180 tasks. Supplying the reference sequence to the corresponding frozen executors yields 91.7\% and 82.8\% on Pair and 93.3\% and 90.0\% on Depth. All required primitives are in the predictor's vocabulary. These runs illustrate how errors in program recovery can obscure execution accuracy.
\fi
\end{document}